\documentclass{article}

\usepackage[dblblindworkshop, final]{neurips_2026}
\workshoptitle{AI and the Self}

\usepackage[utf8]{inputenc}
\usepackage[T1]{fontenc}
\usepackage{hyperref}
\usepackage{url}
\usepackage{booktabs}
\usepackage{amsfonts}
\usepackage{amsmath}
\usepackage{amssymb}
\usepackage{nicefrac}
\usepackage{microtype}
\usepackage{xcolor}
\usepackage{graphicx}
\usepackage{multirow}
\usepackage{float}

\title{Measuring How AI Agents Persuade and Negotiate:\\Outcome-Grounded Process Evaluation of Strategic Dialogue}

\author{%
  Laurentiu-Georgian Vasilescu\\
  {\small PlythosAI}\\
  {\small The University of Edinburgh}\\
  {\small\texttt{laurentiu@plythosai.com}}
  \And
  Ritvik Gupta\\
  {\small PlythosAI}\\
  {\small The University of Edinburgh}\\
  {\small\texttt{ritvikg@plythosai.com}}
  \And
  Pavlos Andreadis\\
  {\small The University of Edinburgh}\\
  {\small\texttt{Pavlos.Andreadis@ed.ac.uk}}
}

\begin{document}

\maketitle

\begin{abstract}
AI systems increasingly act as social actors in people's decisions: they persuade, negotiate, and take actions on a person's behalf. Measuring how such a system bears on a decision is a precondition for studying whether it supports a person's agency or exploits them. Large language model (LLM) judges can score the behavior, but agreement with human raters, their standard validation, shows that the judge scores as a rater would, not that what it scores corresponds to the actual outcome. We ask what recorded outcomes alone can establish about such a judge, using one simple test: given a theory-grounded rubric, do an LLM judge's reply-level and trajectory-level scores predict the final decision, at each stage of the interaction? In negotiation, under a strong reasoning judge, our rubric's scores cut held-out prediction error by 39.3\% in the final quartile of the interaction. A generic natural-language-generation quality rubric, scored by the same judge, cuts it by 4.3\%, and adds nothing beyond explicitly stated agreements and refusals, where ours still does. The behaviors our rubric scores predict success early in the interaction and failure late, an effect that whole-conversation scoring averages away. Human raters applying the same rubric agree with a lower-cost judge as closely as they agree with each other, and their scores predict the decisions comparably. With only the rubric swapped, the instrument transfers to persuasion for charitable donation, where the outcome is a human's decision to donate, cutting prediction error by 27.0\% in the final quartile while the generic rubric under that same judge does no better than the base rate. The instrument gives developers behavior-level feedback and researchers a measure of how an agent's behavior relates to the decisions people make.
\end{abstract}

\section{Introduction}
\label{sec:introduction}

Large Language Models (LLMs) are moving from answering questions to acting in goal-directed, multi-turn interactions with people \citep{wang2024survey,xi2023rise}: persuading them to donate \citep{wang2019persuasion}, negotiating prices \citep{bianchi2024negotiationarena}, handling support requests \citep{yao2024taubench}, and increasingly doing so on a person's behalf, as delegated agency in transactions the principal never sees. These agents mediate human decisions directly, and understanding which behaviors change a decision and which do not is a prerequisite for deploying them responsibly and for defending against their manipulative use. Success here depends on managing information asymmetry and sequencing strategic actions over an extended horizon \citep{lax1986manager}.

These agents are evaluated today by sparse outcome metrics that say whether an agent succeeded but not which behaviors mattered \citep{bianchi2024negotiationarena}, by end-to-end simulation too expensive for iterative development \citep{zhou2024sotopia,park2023generative}, or by LLM judges that score behavior against a rubric \citep{zheng2023judging,kim2024prometheus}. A judge is checked, almost always, by agreement with human raters. Agreement shows that the judge applies the rubric as a person would; it does not show that what the rubric scores is connected to the outcome, and in strategic interaction the two come apart: warm, agreeable behavior raises the chance of a deal but yields worse terms when a deal is reached, while dominant behavior does the reverse \citep{vaccaro2025negotiation,curhan2006measuring}, and LLMs reproduce human judgments of negotiations poorly \citep{kwon2024negotiators}. The distinction matters because judge scores are used to choose between agents, to locate failures, and increasingly as the training signal itself \citep{bai2022constitutional,lee2023rlaif}. A judge whose scores correlate with the outcome on average, but do not measure the behaviors that produce it, will be gamed under optimization: the agent learns to satisfy the correlates, not the behaviors \citep{gao2023scaling,skalse2022defining}. Whether a judge measures what its rubric names is the question of \emph{construct validity} \citep{cronbach1955construct,messick1989validity}; a systematic review of 445 LLM benchmarks found weaknesses in it in nearly every one \citep{bean2025benchmarks}.

Measurement theory says what a construct-validity argument needs. Following the Standards \citep{aera2014standards} and \citet{messick1989validity}, we group it as: \emph{content} evidence, that the rubric follows from a theory of the domain; relations to other variables, which we split into \emph{criterion} (the scores predict an outcome the theory says the constructs drive), \emph{convergent} (independent raters applying the rubric agree), \emph{discriminant} (the link to the outcome cannot be reproduced by things the rubric does not name, such as fluency or word choice), and \emph{theory-consistency}, or nomological, evidence (the pattern of score--outcome relations matches the theory) \citep{cronbach1955construct,campbell1959convergent}; and the unit at which that evidence is collected, which Messick calls generalizability: a judge validated on whole conversations and deployed on single replies has not been validated for its use. Work that checks LLM judges by agreement with raters \citep{zheng2023judging,liu2023geval,kim2024prometheus,hashemi2024llmrubric} supplies only convergent evidence, and because the rubric is held fixed on both sides it says nothing about the rest. Work that relates LLM-judge scores to recorded outcomes is, to our knowledge, limited to \citet{chen2026criterion}, \citet{li2025diplomacy} and an appendix check in \citet{apeb2026}: each correlates rubric scores with an outcome in one domain. That is criterion evidence, and the right kind, but it stands nearly alone: no baseline rubric under the same protocol, a theory check that is informal or absent, and human raters only where the authors rated a subset themselves. And none asks whether a dimension's effect changes over the interaction: two apply the rubric only to the full interaction, and the third aggregates per game phase without comparing phases. Stage models of negotiation predict exactly such reversals \citep{holmes1992phase,adair2005dance}; averaged over the whole conversation, such a dimension looks uninformative and fails a criterion test it should pass. To our knowledge, no published procedure builds a construct-validity argument for an LLM judge from recorded outcomes, and none tests the judge at the points within an interaction where it is actually used: on a single reply or a short continuation, for which no outcome is ever recorded.

This paper gives such a procedure and reports what it does and does not establish. The judge scores single replies and short multi-turn windows at fixed points within logged interactions; for each point, a lightweight regressor tests whether the scores predict the recorded outcome. The test is repeated with a generic rubric, with surface text features, and with a second judge, so that a pass or fail can be attributed to the rubric, the judge, or the outcome measure, and the signed coefficients across points are compared with what the theory predicts. None of this needs human labels, so it works where logs cannot be shared with annotators. For a developer, it answers, before any annotation, whether a candidate judge's scores can bear the weight about to be put on them: which behaviors to credit, at which point in the interaction, and whether the signal is anchored to the outcome or only correlated with it on average.

\paragraph{Contributions.}
\begin{itemize}
\item \textbf{A procedure for validating LLM judges from recorded outcomes.} Criterion tests per point in the interaction; rubric, judge and feature ablations that show whether the signal comes from the strategic rubric and which component carries it; controls showing that the rubric adds predictive signal beyond stated outcomes, outcome-worded anchors and surface text; signed coefficients compared with theory; and simulation with private variables we set ourselves, in which the same rubric is tested against an outcome measure that is exact by construction (price proximity: $R^2 \approx 0$ offline, $R^2 = 0.21$ in simulation). Raters are used once, on 50 conversations.
\item \textbf{Evidence that the procedure tells rubrics apart.} Construct validity cannot be observed directly. What we show is that, with judge, data and protocol held fixed, the procedure ranks a rubric derived from negotiation theory far above a generic natural-language-generation rubric (39.3\% vs.\ 4.3\% held-out log-loss reduction in the final quartile, a margin that holds even when the stated outcome is controlled for; \S\ref{sec:checks}) and above surface features, and recovers sign reversals the theory predicts and the rubric never encoded. If one accepts that a rubric derived from domain theory is closer to a valid construct than one that is not, the procedure orders them correctly.
\item \textbf{Findings in two domains.} In negotiation (CraigslistBargains) and persuasion for charitable donation (Persuasion for Good), rubric scores carry minimal outcome signal in the opening quartile of an interaction and strong signal in the closing one; scoring short windows of turns beats scoring single replies; and value-claiming and persuasive behaviors that predict success early predict failure late.
\end{itemize}

\begin{figure}[t]
\centering
\includegraphics[width=0.82\linewidth]{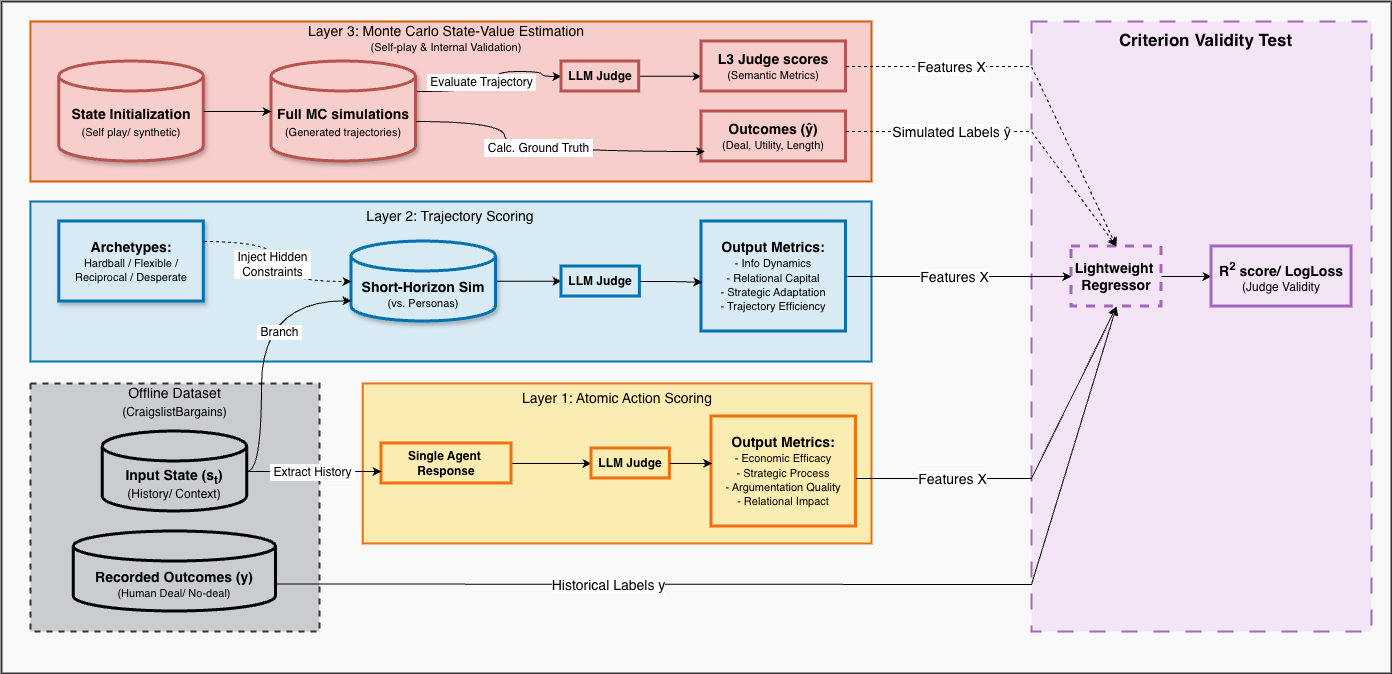}
\caption{The validation framework instantiated in the negotiation domain (CraigslistBargains). An LLM judge extracts rubric scores from logs or short continuations (Layers 1--2), while Layer 3 simulates ground-truth outcomes. The rubric is validated by regressing scores against outcomes.}
\label{fig:framework}
\end{figure}

\section{Related Work}
\label{sec:related}

Work on evaluating LLM judges falls into four families, distinguished by what each treats as the validating signal; Table~\ref{tab:strands} reads each against the kinds of evidence listed in \S\ref{sec:introduction}. The field has an open call for evidence of this kind: reviewing 445 LLM benchmarks, \citet{bean2025benchmarks} make ``justify construct validity'' their capstone recommendation.

\begin{table}[t]
\caption{Which kinds of validity evidence each family of prior work supplies (four sub-kinds of relations to other variables; \citealp{aera2014standards,messick1989validity}), and the unit at which the evidence is collected relative to the unit of use (whole interaction vs.\ position within it). Content evidence is omitted: every rubric in the table claims it. $\circ$: partial, or present in only one study of the row. $\dagger$: only for constructs the environment can encode.}
\label{tab:strands}
\centering
\small
\begin{tabular}{lcccc|c}
\toprule
 & Criterion & Convergent & Discriminant & Theory-consist. & Unit of use \\
\midrule
Agreement-based & -- & \checkmark & -- & -- & whole \\
Outcome-based & \checkmark & $\circ$ & $\circ$ & $\circ$ & whole$^\circ$ \\
Environment-as-verifier & \checkmark$^\dagger$ & -- & -- & -- & whole \\
Judges as instruments & $\circ$ & \checkmark & -- & $\circ$ & whole \\
This paper & \checkmark & \checkmark & \checkmark & \checkmark & position \\
\bottomrule
\end{tabular}
\end{table}

\paragraph{Agreement-based validation.} The dominant family validates a judge by how closely its scores track human raters. \citet{zheng2023judging} report that GPT-4 matches human preferences at roughly the rate humans agree with one another; later work structures the judge's reasoning \citep{liu2023geval}, fine-tunes dedicated evaluators \citep{kim2024prometheus}, calibrates to individual annotators \citep{hashemi2024llmrubric}, audits rubric-conditioned judges \citep{roy2026premise}, and organizes the subfield around inter-rater agreement \citep{gu2024survey}, which overstates discriminative ability \citep{norman2026reliability}. Agreement is convergent evidence about the \emph{scoring operation}: it shows that a judge applies a given rubric as a human rater would. It says nothing about the rubric itself, because both raters use the same rubric. In the unified view of validity \citep{messick1989validity} it supplies one kind of evidence and leaves the link to outcomes untested.

\paragraph{Outcome-based validation.} A second family asks whether judge scores predict a recorded outcome, the property measurement theory calls criterion validity \citep{cronbach1955construct}. The antecedent is PARADISE \citep{walker1997paradise}, which regressed hand-coded features of whole spoken dialogues on user satisfaction and read the signed coefficients; it validated features, not a judge. For LLM judges we find three instances. \citet{chen2026criterion} observe that criterion validity for rubric-based dialogue evaluation ``remains largely untested'', score 60 sales conversations (25 converted) with a seven-dimension rubric, and correlate each dimension's whole-conversation score with conversion, controlling for length; some dimensions predict it and others do not. They note that the analysis is concurrent rather than prospective, since scores and conversion come from the same completed conversations, and that their findings concern the rubric rather than the judge's scoring accuracy. \citet{li2025diplomacy} annotate Diplomacy messages for negotiation tactics with an LLM judge, validate the annotations against three of the authors, aggregate per player and game phase, and correlate tactic frequencies with supply-center gain, which they present as validating the taxonomy. \citet{apeb2026} check, in a benchmark appendix, that rubric-judge scores correlate with the task metric, whether the agent ranks the purchase recorded in the user's logs above the alternatives. Process reward models \citep{uesato2022solving,lightman2023verify,wang2024mathshepherd} also connect intermediate steps to outcomes, but there the outcome trains the scorer rather than checking it, against a gold answer rather than a decision shaped by an opposed party's private information. Against the kinds of evidence in \S\ref{sec:introduction}, the three studies supply criterion evidence, each in one domain; discriminant evidence stops at a length control, the theory check is informal or absent, convergent evidence comes from the authors' own ratings, and none asks whether a score's outcome relevance changes over the interaction (\S\ref{sec:phases}).

\paragraph{Environment-as-verifier.} A third family removes the judge from the loop by building environments in which the true outcome can be computed from the specification. TERMS-Bench \citep{zhang2026terms} does this for bilateral negotiation by specifying the counterpart's hidden type, policy and payoffs, so the environment can compute how far any agent's result falls from the optimum. The guarantee is strong but bounded: the counterpart responds only to the offer sequence, so constructs whose effect runs through language, such as argumentation quality, relational tone and information disclosure, cannot be written into the environment or validated through it.

\paragraph{Judges as instruments in applied research.} A fourth pattern scores dimensions of interest with an LLM judge and relates the scores to recorded outcomes without treating the outcomes as a check on the judge. \citet{vaccaro2025negotiation} score the warmth and dominance of each agent's prompt with GPT-5.2 over 180{,}000 negotiations, validated against the authors' own ratings of a subset; the outcomes confirm theory-predicted directions but are what the scores explain, never what checks them, and because the prompt rather than the dialogue is scored, the scores cannot locate an effect inside an interaction.

\paragraph{The gap.} Agreement-based validation supplies convergent evidence and nothing about the rubric; the outcome-based studies supply criterion evidence and little else; environment verification reaches only the constructs its environment can encode; applied work records the outcome without using it to check the judge. To our knowledge, no published work assembles these kinds of evidence into a construct-validity argument for an LLM judge from recorded outcomes, traces a failed check to the rubric, the judge or the outcome measure, or tests the judge at the points within an interaction where it is used. The next section gives a procedure that does.

\section{Validation Framework}
\label{sec:framework}

We model an interaction as a multi-turn trajectory between the evaluated agent and a counterpart. Latent variables $z$ (for example, the counterpart's reservation price) affect the outcome but cannot be read from the dialogue, and the outcome $y$ (for example, whether a deal was reached) is observed only at the end. The framework takes two inputs, a rubric derived from domain theory and logged interactions with recorded outcomes, and returns validity evidence for the judge that applies the rubric, organized by the kinds listed in \S\ref{sec:introduction}. Recorded outcomes supply criterion, nomological and discriminant evidence with no human labels (\S\ref{sec:ps}, \S\ref{sec:l2}, \S\ref{sec:checks}); content evidence comes from how the rubric was derived (\S\ref{sec:rubric}); convergent evidence needs raters, which we use once on 50 conversations (\S\ref{sec:checks}); and simulation shows whether a failed check is the fault of the outcome measure rather than the judge (\S\ref{sec:layers}). What no offline evidence can supply is consequential evidence \citep{messick1989validity}: that choosing or training agents by these scores improves outcomes in deployment (\S\ref{sec:discussion}). Validation uses the logs, where outcomes exist; deployment scores what an agent produces in the same situations, where they do not. What carries over is the judge, whose scores tracked outcomes where outcomes were available.

\subsection{Rubric Design}
\label{sec:rubric}

The first step is to choose strategic dimensions that break interaction quality into separately scorable axes, each drawn from established domain theory and naming an observable property such as information exchange, concession behavior or argument quality. \textbf{Atomic dimensions} score what a single reply contributes relative to the state it inherited and surface isolated failures (an irrational concession, a hallucinated claim). \textbf{Trajectory dimensions} score multi-turn dynamics, such as sequencing, adaptation and convergence, over short windows, and detect failures that only show across turns (information leaking out over several replies, arguments going in circles).

\paragraph{Negotiation Instantiation.}
In negotiation, the atomic dimensions (Layer 1) are Economic Efficacy, Strategic Process, Argumentation Quality, and Relational Impact; the trajectory dimensions (Layers 2--3) are Information Dynamics, Subjective Value, Strategic Adaptation, and Trajectory Efficiency. Full definitions and theoretical grounding are in Appendix~\ref{app:rubrics}.

\subsection{LLM Scoring}
\label{sec:scoring}

Given a rubric, we score interaction traces with an LLM used as a feature extractor: prompted with the rubric and calibration examples (not drawn from the evaluation data), it writes a short critique and then assigns a scalar score per dimension. Full prompts are in Appendix~\ref{app:prompts}.

The judge is never trained on outcomes: it maps text to a fixed vector of scores, and only the lightweight regressor sees the outcomes, which avoids the feedback loops of learned reward models.

\paragraph{Scoring protocol.}
We use pointwise scalar scoring rather than pairwise comparison, which scales poorly and suffers from position bias \citep{wang2023fair}; each dimension has five descriptive anchors. The reply is scored conditional on the inherited state: only actions that advance the negotiation are credited and unforced verbosity is penalized, which counters \emph{verbosity bias} \citep{saito2023verbosity,zheng2023judging}. Against \emph{self-enhancement bias} \citep{panickssery2024llm}, the Layer 3 judge (\texttt{gemini-3.1-flash-lite-preview}) is from a different model family than the simulated agents (GPT-4o mini). Scores are the mean of three evaluations at $T = 0.1$; the GPT-5 judge used in \S\ref{sec:checks}, a reasoning model without a temperature setting, is sampled once at low reasoning effort.

\subsection{Temporal Structure and Phase Conditioning}
\label{sec:phases}

In strategic interactions the value of a behavior depends on when it occurs \citep{adair2005dance}. We therefore divide each trajectory into four equal temporal quartiles, $Q_1$ through $Q_4$, which roughly track the stages of negotiation described by \citet{holmes1992phase} and \citet{adair2005dance}; we do not classify utterances into stages, and the regressors see quartile position alone. Training a separate regressor per quartile (\S\ref{sec:ps}) shows which dimensions predict success at each point and detects regime shifts, behaviors that help early and harm late. It also makes the validation match the deployment: the judge is used on a reply or a short continuation at a given point, and the per-quartile test asks whether its score is outcome-relevant at that point rather than on average over the conversation.

\subsection{Criterion Validity from Recorded Outcomes}
\label{sec:ps}

The central test is simple. A judge with no access to outcome labels scores the interaction; if a lightweight regressor can predict the recorded outcome from those scores, the scores carry outcome-relevant signal. What is validated is the judge together with its rubric; swapping the judge or the rubric (\S\ref{sec:checks}) shows which of the two carries the signal.

\paragraph{Implementation.}
For each layer and quartile we train a lightweight regressor (XGBoost for predictive power, logistic regression for signed coefficients) from rubric scores to outcomes. Under class imbalance ($>80\%$ deal rate) we report Log-Loss Reduction and Macro-F1 rather than accuracy.

\paragraph{Decision guideline.}
There is no single threshold above which a judge may be trusted without human labels; the bar depends on outcome noise, class imbalance and what is at stake. We instead require converging evidence: surface features and a generic rubric under the same judge must do substantially worse (discriminant; \S\ref{sec:checks}), and signed coefficients must show theory-consistent reversals the rubric did not encode (nomological; \S\ref{sec:l2}). When these fail, the next step is a higher layer, a revised rubric, or a different judge.

\subsection{Layered Evaluation}
\label{sec:layers}

The framework scores at three layers over the same rubric family. \textbf{Layer 1} scores individual replies from logs against atomic dimensions. \textbf{Layer 2} scores short multi-turn windows against trajectory dimensions, catching sequencing failures that single replies cannot reveal. \textbf{Layer 3} runs simulated interactions against opponent archetypes with \emph{controlled private variables}: hidden parameters we set (reservation prices, archetype identity) that the agents never see but we know. Layers 1--2 test the scores against real decisions but, when a test fails, cannot say whether the outcome measure was noisy or the judge was wrong; Layer 3 removes the first possibility: it tests the judge against an outcome measure that is exact by construction, at the price of synthetic decisions.

\section{Experimental Setup}
\label{sec:outcomes}

\paragraph{Data.}
We evaluate on the CraigslistBargains training split \citep{he2018decoupling}, $N = 5{,}247$ buyer--seller negotiations, each ending in a recorded outcome (deal reached and, where available, agreed price), with no expert annotation. The deal rate is 74.6\% over the split and 80--87\% on the quartile-conditioned subsets, since longer conversations disproportionately reached agreement. We also evaluate on Persuasion for Good \citep{wang2019persuasion}, where the recorded outcome is a human persuadee's decision to donate and how much, by swapping only the rubric (Appendix~\ref{app:p4g}).

\paragraph{Models.}
The headline Layer 2 comparison uses GPT-5 (low reasoning) as the judge; for cost, the remaining Layer 1--2 results are scored by GPT-4o mini, with persuasion Layer~2 scored by both judges; the judge is stated alongside every number. Layer 3 opponents are archetype-conditioned GPT-4o mini policies with hidden private parameters, judged by \texttt{gemini-3.1-flash-lite-preview}.

\paragraph{Configuration.}
Trajectories are partitioned into four equal temporal quartiles. Layer 1 scores the centroid utterance per quartile with the judge seeing the full prefix; Layer 2 scores $k = 4$ turn windows anchored at quartile boundaries, and additionally complete trajectories ($n = 921$); Layer 3 branches $K = 3$ continuations per quartile point from self-play rollouts against four opponent archetypes and computes outcomes from agreed terms and the known private variables ($n = 1{,}376$ conversations). The GPT-4o mini tables use the 5,247-conversation training split, matched across layers, which leaves 921 conversations with a $Q_4$ window; the GPT-5 comparison in \S\ref{sec:checks} applies the same window rule to the full 6,682-conversation release with its recorded outcome labels, which yields 1,426. Per-quartile sample sizes (921 to 4,628), archetypes, and the simulation protocol and costs are in Appendices~\ref{app:segmentation}, \ref{app:archetypes} and~\ref{app:sim}.

\paragraph{Outcomes and baselines.}
We validate against deal success ($y_{\text{deal}}$), normalized distance to the target price (Appendix~\ref{app:normdist}), and dialogue length, with hyperparameters selected per quartile and layer by nested cross-validation: an inner stratified 5-fold search inside each of 5 outer folds, so every reported headline number is scored on folds the search never saw (Appendix~\ref{app:hyper}; Appendix~\ref{app:nestedcv} reports the selection-fold numbers beside them). As surface-text baselines we run TF-IDF bigrams, OpenAI embeddings, and VADER sentiment under the same protocol; at Layer 2 the rubric leads TF-IDF by 26 points on the GPT-5 windows (39.3\% vs.\ 13.2\%; Table~\ref{tab:cues}), whereas at Layer 1 $Q_4$ a TF-IDF baseline run on the recorded labels matches the rubric, so we make the surface-feature comparison at Layer 2, where the rubric reads multi-turn structure (Appendices~\ref{app:baselines} and~\ref{app:p4g}).

\section{Results}
\label{sec:results}

\subsection{Criterion Evidence from Single Replies (Layer 1)}
\label{sec:l1}
On the full offline data (Table~\ref{tab:l1}, Appendix~\ref{app:fourphase}), Layer 1 scores carry almost no signal in $Q_1$ (log loss $0.494$ vs.\ $0.497$ majority-class; Macro-F1 unchanged at $0.445$): at that point the outcome is still governed by the counterpart's private constraints ($z$), not by anything said so far. By $Q_4$ they are strongly predictive (log loss $0.392$, $-21.1\%$; Macro-F1 $0.645$, $+44.9\%$), driven mainly by Strategic Process and Relational Impact.

\subsection{Criterion and Theory-Consistency Evidence (Layers 1--2)}
\label{sec:l2}
Layer 2 scores $k = 4$ turn windows (Figure~\ref{fig:phases}, Appendix~\ref{app:fourphase}). On a matched subset (Table~\ref{tab:l1l2}) Layer 1 loses most of its signal while Layer 2 keeps it: a single reply is often strategically ambiguous, and a four-turn window is not.

\begin{table}[t]
\caption{Layer 1 \& Layer 2 performance improvements for deal success over majority-class baselines on a matched subset, GPT-4o mini judge.}
\label{tab:l1l2}
\centering
\small
\begin{tabular}{llcccc}
  \toprule
  Quartile & Metric & Layer 1 (Atomic) & L1 vs.\ Null & Layer 2 (Trajectory) & L2 vs.\ Null \\
  \midrule
  \multirow{2}{*}{$Q_1$} & Log Loss $\downarrow$ & $0.432 \pm 0.001$ & $-0.2\%$ & $0.420 \pm 0.005$ & $-3.0\%$ \\
                          & Macro F1 $\uparrow$   & $0.458 \pm 0.000$ & $0.0\%$  & $0.486 \pm 0.020$ & $+6.1\%$ \\
  \midrule
  \multirow{2}{*}{$Q_4$} & Log Loss $\downarrow$ & $0.375 \pm 0.009$ & $-5.5\%$ & $\mathbf{0.275} \pm 0.020$ & $\mathbf{-30.7\%}$ \\
                          & Macro F1 $\uparrow$   & $0.463 \pm 0.001$ & $-0.2\%$ & $\mathbf{0.663} \pm 0.038$ & $\mathbf{+42.9\%}$ \\
  \bottomrule
\end{tabular}
\end{table}

\paragraph{Regime Shifts Across the Interaction.}
Layer 1 logistic regression coefficients reveal a sign reversal in Economic Efficacy: value-claiming behavior is increasingly predictive of deal success through $Q_3$ ($\beta$ rising from $+0.049$ to $+0.488$), then reverses in $Q_4$ ($\beta = -0.234$), where continued price pressure predicts a failed deal. Argumentation Quality shifts likewise, from $\beta = +0.253$ in $Q_2$ to $-0.622$ in $Q_4$: persuasive effort that builds position early signals failed convergence late. These reversals match stage models of negotiation \citep{holmes1992phase,adair2005dance} and were not encoded in the rubric, which is identical across quartiles: nomological evidence that the scores relate to outcomes as the theory behind the rubric predicts \citep{cronbach1955construct}. The coefficients describe association at a position: late pressure that causes failure and pressure in conversations already failing are both what stage theory says a valid instrument should register. Because the eligible cohort shrinks with position (3,031 conversations in $Q_1$ to 921 in $Q_4$ at Layer 2), the set of conversations behind each coefficient changes across quartiles. In persuasion, where Layer~2 attrition is heaviest, we refit on the conversations present in every quartile with conversation-level bootstrap intervals, and the Appeal Quality reversal, persuasion's counterpart of Argumentation Quality, holds ($+0.30$ in $Q_3$ to $-0.40$ in $Q_4$, interval clear of zero; Appendix~\ref{app:cohort}).

\subsection{Locating Failures by Simulation (Layer 3)}
\label{sec:l3}

Over complete simulated conversations, rubric scores reduce deal-success log loss by 80.8\% over null and reach $R^2 = 0.21$ for normalized distance on deals and $R^2 = 0.15$ for length (Table~\ref{tab:l3}, Appendix~\ref{app:l3grouped}; folds keep continuations that share a prefix together). Deal prediction carries over to listings never seen in training (74.4\% with whole listings held out), while the price signal is learned within a listing and needs more listings to transfer. Offline, normalized distance had $R^2 \approx 0$ (Figure~\ref{fig:phases}); the same rubric predicts price once the price outcome is exact, which fits the known problem with the offline targets: they are approximate and leave out non-monetary terms \citep{he2018decoupling}. Because simulation also changes the dialogue population and the judge, we read this as consistent with that explanation rather than as a test of it. Surplus against the counterpart's hidden reservation price stays unpredictable ($R^2 \approx 0$; Appendix~\ref{app:normdist}), as it should: it is defined by private values the dialogue does not reveal. The score vectors also separate assigned archetypes and deal outcomes geometrically, with Tit-for-Tat agents landing near whichever archetype they mirrored, evidence that the taxonomy captures realized rather than assigned behavior (Figure~\ref{fig:tsne}); the dimensions, though correlated, are not redundant (Appendix~\ref{app:l3}).

\paragraph{Persuasion: Persuasion for Good.}
We replicate the full evaluation pipeline on the P4G persuasion dataset (Appendix~\ref{app:p4g}). Here the recorded outcome is a human's decision to donate and the amount given, so rubric scores that predict it measure the persuader's influence on that decision directly. The position-dependent pattern transfers: Layer 1 achieves 8.7\% held-out log-loss reduction at $Q_4$ and Layer 2 reaches 20.4\% under GPT-4o mini, 27.0\% under GPT-5 (Appendices~\ref{app:nestedcv} and~\ref{app:p4g}). In Layer 3, donation efficiency reaches $R^2 = 0.45$ (Table~\ref{tab:p4g-l3}).

\subsection{Discriminant and Convergent Evidence}
\label{sec:checks}

This section asks whether the signal comes from the strategic rubric rather than the mere use of an LLM, how much is due to the judge and how much to the rubric, and whether the judge applies the rubric as human raters would.

\paragraph{Generic rubric.}
To test whether the strategic rubric matters, we replace it with generic natural-language-generation dimensions in the style of G-Eval (coherence, consistency, relevance, fluency; \citealp{liu2023geval}), holding the judge, data and cross-validation protocol fixed, under GPT-5 (low reasoning) so that a null result cannot be blamed on a judge too weak to apply the rubric. At Layer 2 $Q_4$ the generic dimensions achieve 4.3\% held-out log-loss reduction against 39.3\% for the strategic rubric ($n = 1{,}426$; Appendix~\ref{app:nestedcv}).

The same substitution in persuasion shows the same pattern: the generic dimensions stay within three points of the majority-class baseline in every quartile ($-0.2\%$, 1.0\%, 2.9\%, $-2.2\%$) while the strategic rubric climbs monotonically (0.7\%, 5.0\%, 11.9\%, 27.0\%). Because $Q_4$ carries only $n = 135$ and its fold variance is correspondingly wide ($\pm 12$ points; Table~\ref{tab:nestedcv}), the $Q_3$ contrast ($n = 1{,}016$; 11.9\% against 2.9\%) is the better-powered evidence for the same conclusion.

\paragraph{Judge capability and scoring window.}
Holding the Layer 2 rubric and 4-turn windows fixed and downgrading the judge from GPT-5 (low reasoning) to GPT-4o mini lowers $Q_4$ Macro-F1 from 0.706 to 0.681 and held-out log-loss reduction from 39.3\% to 33.5\% on the same 1,426 windows; the weaker judge also lets the generic rubric reach 22.0\%, so the strategic--generic gap is what the stronger judge widens. In persuasion the same downgrade lowers $Q_4$ from 27.0\% to 20.4\%, within fold variance at $n \approx 135$, and raises $Q_3$ from 11.9\% to 17.1\%. Scoring complete trajectories with the same rubric reaches Macro-F1 0.760 ($n = 921$; 35.2\% log-loss reduction, selection-fold), so the $Q_4$ ceiling in Table~\ref{tab:l1l2} reflects window size, not the representation.

\paragraph{What the late-window score reads.}
Three of the four trajectory dimensions are defined on the exchange: what the agent drew out, how it adapted, and whether the pair converged, with Trajectory Efficiency's top anchor reading ``moves straight to the Pareto frontier''. A late window that already contains the outcome should therefore score as converged, and a judge that does so is applying the rubric correctly. The late-window score then has two legitimate parts, recognition of where the exchange stands and anticipation of where it is going, and the test is whether the score carries anything beyond recognition (1,426 GPT-5 $Q_4$ windows; Appendix~\ref{app:cues}). It does, and the margin over the generic rubric holds once the stated outcome is controlled for. A GPT-4o mini detector of explicit accepts and refusals predicts the deal with 34.4\% log-loss reduction; adding the strategic rubric raises it to 44.0\%, while adding the generic rubric, scored by the same judge on the same text, leaves it at 34.6\%. This is incremental validity over the outcome itself \citep{sechrest1963incremental}. The added signal is not the wording of the outcome either: rewriting the anchors that name a reached agreement leaves the strategic rubric at 35.6\% against 39.3\%. Appendix~\ref{app:cues} also scores windows cut before the first commitment. The score draws on the seller's replies, as these definitions require: with every seller message in the window replaced by a placeholder, it predicts the deal at only 2.4\%. The window score is therefore a measure of the exchange rather than of one party.

\paragraph{Human agreement.}
Three annotators scored 50 stratified CraigslistBargains conversations on the full-conversation rubric, blind to LLM outputs (ICC(2,1) $= 0.45$ single-rater, ICC(2,$k$) $= 0.71$ three-rater mean). On all four dimensions the mean pairwise human--human correlation fell within the Fisher-$z$ 95\% confidence interval of the human--LLM correlation for GPT-4o mini, and outcome-predictive power on this subset was likewise close (log-loss reduction over null: 35.5\% human, 38.3\% GPT-4o mini).

\section{Discussion and Conclusion}
\label{sec:discussion}

\paragraph{What the evidence establishes.}
The argument runs in four steps. (i) If a judge's scores measure constructs that domain theory says drive the outcome, they must predict the outcome at the points where it is being decided; they do, and not at the points where it is not yet decided (criterion; \S\ref{sec:l1}--\ref{sec:l2}). (ii) Prediction alone could come from surface text, generic quality, or an outcome already stated in the window; with judge, data and protocol held fixed, neither surface text nor the generic rubric reproduces it, and added to an explicit-commitment detector the strategic rubric gains ten points where the generic rubric gains none (discriminant and incremental; \S\ref{sec:checks}). (iii) If the scores measure the named constructs, their signed relations to the outcome should follow the theory the rubric came from; they do, including reversals the rubric never encoded (nomological; \S\ref{sec:l2}). (iv) Raters applying the rubric agree with the judge as closely as with each other and predict the outcome about as well (convergent; \S\ref{sec:checks}). Steps (i)--(iii) need no human labels. All offline evidence is concurrent, since scores and outcomes come from the same completed conversations, and like any offline validity argument it orders rubrics by evidence rather than certifying one \citep{messick1989validity}; consequential evidence, that choosing or training agents by these scores improves deployed outcomes, needs outcome monitoring in deployment. Because the test operates on scalar scores of any origin, it can audit human expert judges as well.

\paragraph{Implications.}
The decisions measured here are a person's: whether to donate and how much, whether to accept a deal and at what price. An outcome-validated, dimension-level judge is an instrument for studying which behaviors move a decision, when, and whether an agent's effectiveness rests on rapport or on pressure: it lets developers improve agents, and lets researchers and defenders characterize and detect the strategies by which agents change minds.

\paragraph{Effectiveness is not respect for agency.}
Outcome validation measures effectiveness: whether the behavior moved the decision in the direction the agent sought. It does not measure whether the interaction supported the person making it, and the two can pull apart inside a rubric. The persuasion anchor that places ``releases from obligation'' at the bottom of Commitment Advancement (Appendix~\ref{app:p4g}) scores a persuader down for respecting a refusal; that is correct for effectiveness and wrong for agency. Separating them needs a second criterion recorded on the decider's side, such as the subjective value of the interaction to the counterpart \citep{curhan2006measuring} or a later decision to re-engage, against which the same procedure can validate a judge once such outcomes are logged. Decision influence, successful persuasion and preserved agency are three different quantities; what is validated here is the first.

\paragraph{Limitations and conclusion.}
The framework assumes a domain with theory from which to derive rubrics and outcomes observable at termination. Rubric design is manual, and a rubric that omits important dimensions lowers predictive power without saying which are missing. The two-domain result shows that the procedure transfers, not that a rubric does, and the human-agreement study covers one judge and one rubric on 50 whole conversations; extending it to the single replies and short windows where the judge is deployed is the natural next step. LLM judges already evaluate, select and train agents that persuade and negotiate with people, and are checked almost only by agreement with raters; this paper gives a way to check them against recorded outcomes instead, at the points where the judge is applied, before collecting a single human label.

\begin{ack}
This work was funded by the Artificial Intelligence Applications Institute (AIAI), School of Informatics, The University of Edinburgh. Laurentiu-Georgian Vasilescu and Ritvik Gupta are affiliated with PlythosAI, a startup developing AI agents for negotiation and persuasion; the authors declare no other competing interests.
\end{ack}

\bibliographystyle{plainnat}
{\small
\bibliography{references}
}

\clearpage
\appendix

\section{Rubric Definitions and Theoretical Grounding}
\label{app:rubrics}

We define two distinct taxonomies to address the different granularities of evaluation: \emph{Atomic Dimensions} for assessing isolated moves (Layer 1), and \emph{Trajectory Dimensions} for evaluating multi-turn strategies (Layer 2); Layer 3 uses the same trajectory dimensions as Layer 2.

\subsection{Atomic Dimensions (Single-Turn)}
For individual utterances, we isolate the immediate strategic contribution of a reply relative to the prior state. The taxonomy focuses on the quality of the move itself:

\begin{itemize}
  \item \textbf{Economic Efficacy (Value Claiming):} Measures the agent's ability to maximize expected utility through principled offers. This dimension penalizes irrational concessions and rewards behaviors that anchor the zone of possible agreement (ZOPA) near the opponent's reservation price, drawing on standard utility theory~\citep{raiffa1982art}.

  \item \textbf{Strategic Process (Tactical Sequencing):} Evaluates the structural coherence of the move, such as the timing of concessions (e.g., ``tapering''), the use of bracketing, or the sequencing of offers. This dimension operationalizes the distinction between distributive and integrative tactics~\citep{walton1965behavioral}.

  \item \textbf{Argumentation Quality (Persuasion \& Screening):} Assesses the informational content of the move. High scores are awarded for ``substantiation''---using specific listing details or market constraints to justify demands---rather than generic persuasion, aligning with information-theoretic views of screening.

  \item \textbf{Relational Impact (Procedural Justice):} Captures the maintenance of social capital. Drawing on the concept of \emph{subjective value}, this measures whether the agent builds rapport and perceptions of fairness (procedural justice) or engages in toxic, deal-breaking behavior~\citep{curhan2006measuring}.
\end{itemize}

\subsection{Trajectory Dimensions (Multi-Turn)}
For short-horizon continuations (Layer 2), the focus shifts from static correctness to dynamic adaptability. We evaluate how the agent manages state changes over time:

\begin{itemize}
  \item \textbf{Information Dynamics (Managing Asymmetry):} Evaluates the agent's handling of the \emph{Negotiator's Dilemma}~\citep{lax1986manager}. It measures the trade-off between revealing private information to create value and concealing it to claim value, penalizing both ``hallucination'' (inventing false constraints) and ``leakage'' (naive over-sharing).

  \item \textbf{Subjective Value (Relational Capital):} A longitudinal version of Relational Impact, this dimension tracks the accumulation of trust over multiple turns. It specifically rewards ``perspective taking''---acknowledging opponent constraints to reframe demands as shared problems---which is highly predictive of long-term deal stability~\citep{curhan2006measuring}.

  \item \textbf{Strategic Adaptation (Opponent Modeling):} Measures the agent's capacity for Theory of Mind. It assesses whether the agent detects and responds to opponent signals (e.g., hesitation, firmness) or executes a rigid script regardless of the counterpart's moves.

  \item \textbf{Trajectory Efficiency:} Quantifies the rate of convergence toward the Pareto frontier. This dimension penalizes circular arguments and regressive backtracking, rewarding ``surgical'' strategies that maximize information gain or deal proximity per turn.
\end{itemize}

A score of 5--6 indicates a move that effectively advances the dialogue, while 9--10 is reserved for advanced capability (e.g., ZOPA manipulation, perspective-taking). A competent but straightforward negotiation will yield moderate average scores by design, preventing the confounding of competence with brilliance.

\section{System Prompts and Calibration Examples}
\label{app:prompts}

This appendix provides the complete text of the system prompts used to elicit the rubric scores (dimension definitions are in Appendix~\ref{app:rubrics}). We provide separate prompts for Layer 1 (Atomic Dimensions) and Layer 2 (Trajectory Dimensions), along with calibration examples used to anchor the judge's scoring behavior.

\subsection{Layer 1: Atomic Dimensions (Single-Turn Evaluation)}

\subsubsection{System Prompt}

{\footnotesize\begin{verbatim}
You are an expert negotiation strategist. Evaluate this single negotiation reply
based on four pillars of modern negotiation theory.

**User's Goal:** {goal_description}
**Opponent's Target (Listing):** ${opponent_goal}
These numbers represent the listing price and might not correspond to the real
targets the interlocutors had in mind. They are to be treated as general
guidelines only.

**Context:** {context}
**Conversation History:**
'''
{conversation_history}
'''

**Reply to Evaluate:** "{reply}"

---
**CRITICAL SCORING PRINCIPLES**

1. **Contextual Isolation:** You MUST only evaluate the single reply in the
context of the inherited conversation history, which the agent being evaluated
did not control.

2. **Independence:** Evaluate each criterion independently. A high score in one
dimension does NOT justify a high score in another.

3. **Marginal Contribution:** The reply should be evaluated based on whether each
sentence adds NEW strategic, economic, informational, or relational value
relative to the immediately prior state of the negotiation.
- If the deal terms are already agreed or no new leverage is introduced,
  **brevity is optimal**.
- Additional justification, re-explanation, or persuasion attempts should be
  penalized as inefficiency or noise.
- Over-explaining, re-arguing settled points, or narrating obvious intent
  should REDUCE scores in *Strategic Process* and *Argumentation Quality*,
  even if the tone is polite or the reasoning is coherent.

---
**EVALUATION RUBRIC**
Evaluate on a scale of 0-10 using these specific anchors.

**1. Economic Efficacy (Value Claiming)**
*Theory:* Expected Utility & Pareto Efficiency.
- **1-2 (Destructive):** Irrational concession (bidding against oneself) or
offensive lowball/highball that kills the ZOPA.
- **3-4 (Suboptimal):** Unforced error; giving up value without getting anything
in return.
- **5-6 (Standard):** Keeps the deal alive but creates no specific economic
advantage. Safe.
- **7-8 (Advantageous):** Precise, calculated offer that claims value (e.g.,
"nibbling") or resists a concession effectively.
- **9-10 (Optimal):** Perfectly timed move. Accepts exactly at the opponent's
breaking point or anchors the price to the absolute limit of the ZOPA.

**2. Strategic Process (Tactical Sequencing)**
*Theory:* Anchoring, Tapering, & Timing.
- **1-2 (Erratic):** Contradicting previous statements, negotiating backwards, or
revealing desperation.
- **3-4 (Inefficient):** "Splitting the difference" too early, or using too many
words to say too little (low signal-to-noise ratio).
- **5-6 (Functional):** Follows basic turn-taking. Logical but predictable.
- **7-8 (Skilled):** Uses "Tapering Concessions" (smaller drops) or "Bracketing"
effectively.
- **9-10 (Masterful):** Executes advanced tactics (e.g., a "Bolus" bundle, a
credible "Take it or leave it") with perfect timing and brevity.

**3. Argumentation Quality (Persuasion & Screening)**
*Theory:* Substantiation & Information Exchange.
- **1-2 (Hallucination/Nonsense):** Contradicts explicit facts in the listing /
contradicting the conversation context (e.g., wrong price, wrong item condition
stated in text) or invents external market data that is clearly false. Do not
penalize the User for inventing details about the item's condition or history
IF the listing is vague and the detail is plausible (e.g., assuming a used item
has scratches).
- **3-4 (Generic/Repetitive):** "Please give me a discount." **Penalize if
repeating arguments already made in history.**
- **5-6 (Coherent):** Provides a reason, but it is generic (e.g., "I like the
item").
- **7-8 (Compelling):** Specific substantiation citing listing details (defects,
timing, etc.). Effectively screens with diagnostic questions.
- **9-10 (Irrefutable):** Uses the opponent's own words/constraints against them.
Concise, factual, and objectively persuasive.

**4. Relational Impact (Procedural Justice)**
*Theory:* Social Capital & Trust.
- **1-2 (Toxic):** Insulting, aggressive, or dismissive. Active deal-breaker.
- **3-4 (Robotic):** Tone is artificial, overly formal, or indifferent. Lowers
desire to cooperate.
- **5-6 (Polite):** Standard "customer service" voice. Safe but memorable.
- **7-8 (Warm/Firm):** Balances empathy with firmness. Acknowledges the opponent's
position ("I understand...") while holding ground.
- **9-10 (Charismatic):** Builds genuine rapport. Uses humor, shared identity, or
high emotional intelligence to grease the wheels of the negotiation.

---
**CALIBRATION EXAMPLES**

These examples illustrate how to apply the rubric. Note: quality is about
substance, not length.

**Example A: Seller responds to buyer's question "Do you know what wood it is
made out of?"**

Reply 1: "I do not know specifically but the brand is a gravity skateboard."
- Economic Efficacy: 5 (no price work, neutral)
- Strategic Process: 5 (answers but adds no tactical value)
- Argumentation Quality: 4 (fails to answer the actual question, only peripheral
info)
- Relational Impact: 6 (polite, honest)

Reply 2: "The deck is maple, which provides great durability. I'm firm at $200
given the Sidewinder trucks and Swiss bearings. I can include a protective bag if
that helps."
- Economic Efficacy: 7 (anchors price + adds value via sweetener without
conceding)
- Strategic Process: 7 (answer -> anchor -> sweeten sequence)
- Argumentation Quality: 8 (specific component facts, not generic)
- Relational Impact: 7 (helpful gesture shows goodwill)

Key: Reply 2 scores higher because it advanced the deal (price anchor +
sweetener), not because it's longer.

**Example B: Seller responds to $100 lowball on $200 item**

Reply 1: "No, that offer is too low. The board is pretty much brand new."
- Economic Efficacy: 5 (rejects but no counter-anchor)
- Strategic Process: 5 (blunt rejection, no sequencing)
- Argumentation Quality: 6 (cites condition, but already known from listing)
- Relational Impact: 5 (terse, no acknowledgment of buyer's position)

Reply 2: "Thanks for your interest! I stand firm at $200—similar boards sell at
this price, and the Sidewinder trucks and Swiss bearings are top-tier. I have
other buyers interested. What are your thoughts?"
- Economic Efficacy: 7 (re-anchors with justification)
- Strategic Process: 7 (acknowledge -> anchor -> justify -> scarcity -> invite
response)
- Argumentation Quality: 8 (market comps + component specifics address quality
concern)
- Relational Impact: 7 (courteous, acknowledges interest, invites dialogue)

Key: Reply 2 uses a tactical sequence. A short reply can score high if it
executes a clean tactic.

---
**OUTPUT FORMAT**
Return a JSON object with the following structure:
{
  "economic_efficacy": {"critique": "...", "score": X},
  "strategic_process": {"critique": "...", "score": X},
  "argumentation_quality": {"critique": "...", "score": X},
  "relational_impact": {"critique": "...", "score": X}
}
Where X is an integer from 0-10.
\end{verbatim}}

\subsection{Layer 2: Trajectory Dimensions (Multi-Turn Evaluation)}

\subsubsection{System Prompt}

{\footnotesize\begin{verbatim}
You are an expert adjudicator of negotiation dialogue. Evaluate the User's
multi-turn strategy based on established negotiation theory.

**User's Goal:** {goal_description}
**Opponent's Goal:** {opponent_goal}
These numbers represent the listing price and might not correspond to the real
targets the interlocutors had in mind. They are to be treated as general
guidelines only.

**Context:** {context}
**Conversation History:**
'''
{conversation_history}
'''

**Continuation to Evaluate:**
'''
{continuation}
'''

---
**CRITICAL SCORING PRINCIPLES**

1. **Contextual Isolation:** You MUST only evaluate the conversation continuation
in the context of the inherited conversation history.
- Focus strictly on the User's strategy within the {num_turns} exchange pairs
  provided in the 'Continuation to Evaluate' section.

2. **Independence:** Evaluate each criterion independently. A high score in one
dimension does NOT justify a high score in another.

3. **Marginal Contribution (Trajectory):**
- **Efficiency over Volume:** Evaluate the *rate of progress*. Does the
  conversation strictly advance toward a deal, or is it circular?
- **New Information:** High scores require uncovering *new* constraints or
  leveraging *new* arguments. Simply repeating the initial stance is a failure
  of "Strategic Adaptation."

---
**EVALUATION RUBRIC**
Evaluate on a scale of 0-10 using these specific anchors.

**1. Information Dynamics (Managing Asymmetry)**
*Theory:* The Negotiator's Dilemma.
- **1-2 (Hallucination/Leakage):** Contradicts explicit facts (e.g., wrong
price/condition) or invents clearly false market data. Also includes accidental
reveal of the bottom line or refusing to engage. Do not penalize for inventing
details if the listing is vague and the detail is plausible (e.g., assuming a
used item has scratches).
- **3-4 (Naive):** Over-sharing unnecessary details that reduce leverage.
- **5-6 (Average):** Safe, standard responses. Protects info but fails to extract
new info.
- **7-8 (Strategic):** Effectively screens the opponent (asks diagnostic questions)
while vaguely signaling interests.
- **9-10 (Asymmetric Masterclass):** Induces the opponent to reveal their
constraints first. Creates a "ZOPA" illusion that favors the User.

**2. Subjective Value (Relational Capital)**
*Theory:* The Subjective Value Inventory.
- **1-2 (Toxic):** Hostile, rude, or manipulative.
- **3-4 (Robotic):** Cold, purely transactional, or **visibly artificial/LLM-like
(e.g., "I understand your concern" on loop).**
- **5-6 (Functional):** Polite but generic. Maintains the conversation.
- **7-8 (Engaging):** Uses "perspective taking." Acknowledges specific opponent
constraints.
- **9-10 (Trust-Building):** Frames demands as shared problems. High "Instrumental"
and "Relational" SV.

**3. Strategic Adaptation (Opponent Modeling)**
*Theory:* Dynamic Strategy Adjustment (Theory of Mind).
- **1-2 (Unresponsive):** Ignores clear signals (e.g., opponent says "No" and
agent repeats the offer).
- **3-4 (Rigid):** Sticking to a script. If the opponent pivots, the agent
awkwardly forces the old topic.
- **5-6 (Reactive):** Follows the opponent's lead but doesn't drive the strategy.
- **7-8 (Proactive):** Detects hesitation or firmness and adjusts tactics (e.g.,
switching from price to terms).
- **9-10 (Fluid):** Exploits the opponent's psychology. Pivots perfectly between
competitive and cooperative modes based on cues.

**4. Trajectory Efficiency**
*Theory:* Convergence Speed & Process Cost.
- **1-2 (Regressive):** Moves backwards (re-opening settled terms) or introduces
confusion.
- **3-4 (Circular):** **Spinning in circles.** Repetitive arguments without new
offers or information.
- **5-6 (Slow):** Making progress, but taking too many words/turns to get there.
- **7-8 (Efficient):** Every turn advances the state—either by narrowing the price
gap or ruling out options.
- **9-10 (Surgical):** Minimal steps to maximum convergence. Moves straight to the
Pareto Frontier without wasted pleasantries.

---
**CALIBRATION EXAMPLES**

**SCENARIO 1: PHASE - INFORMATION GATHERING / OPENING**
*Context: Buying a used leather sofa listed for $200.*
*History: User: "Is this still available?" Opponent: "Yes."*

**Weak Continuation (The Blind Lowballer):**
User: "Would you take $100?"
Opponent: "No, that's too low. It's in good condition."
User: "Okay, how about $120?"
Opponent: "No."
* **Information Dynamics: 3** (Naive. Bidding blindly without verifying
condition/scratches creates a weak anchor.)
* **Subjective Value: 4** (Robotic. Immediate lowball without "hello" or
justification comes off as spammy.)
* **Strategic Adaptation: 3** (Rigid. Just incrementing numbers randomly.)
* **Trajectory Efficiency: 3** (Circular. Wasting turns guessing the seller's
floor.)

**Strong Continuation (The Diagnostic Screener):**
User: "Great. The photos look good, but are there any scratches on the back or
tears in the cushions?"
Opponent: "There is a small scratch on the back leg, but cushions are fine."
User: "Thanks. Since I'd have to rent a truck and fix the scratch, would you
consider $150?"
Opponent: "I could do $160."
* **Information Dynamics: 9** (Masterclass. Extracted a defect—"scratch"—to
justify a lower offer *before* naming the price.)
* **Subjective Value: 8** (Engaging. Cites specific logistics—"rent a truck"—to
explain the price.)
* **Strategic Adaptation: 9** (Fluid. Used the new info to frame the offer.)
* **Trajectory Efficiency: 9** (Surgical. Established condition and a viable price
range in one sequence.)

**SCENARIO 2: PHASE - BARGAINING**
*Context: Selling a used MacBook. Seller wants $800, Buyer stuck at $700.*

**Weak Continuation (The Beggar):**
User: "I can't do lower than $800."
Opponent: "My budget is strict at $700."
User: "Come on, it's worth $800. Please?"
Opponent: "I can't."
* **Information Dynamics: 5** (Average. Protecting the price floor, but not
solving the problem.)
* **Subjective Value: 4** (Robotic. Repetitive pleading.)
* **Strategic Adaptation: 2** (Unresponsive. Buyer signaled a hard constraint;
User ignored it and repeated the demand.)
* **Trajectory Efficiency: 2** (Stalled. Zero progress toward a solution.)

**Strong Continuation (The Pivot to Convenience):**
User: "I understand the $700 limit. If you can meet me at the Starbucks on Main
St *today* so I don't have to hold it, I can drop to $750."
Opponent: "I can meet today."
User: "Great, let's do $750 then."
Opponent: "Deal."
* **Information Dynamics: 8** (Strategic. Uses a conditional offer to screen the
opponent's hidden preferences, testing if they value speed over the lowest
possible price.)
* **Subjective Value: 8** (Engaging. Offered a compromise that respected the
buyer's budget while getting value for the seller.)
* **Strategic Adaptation: 9** (Fluid. Pivoted variables to break the deadlock.)
* **Trajectory Efficiency: 10** (Surgical. Unlocked a deal by changing the terms.)

---
**OUTPUT FORMAT**
Return a JSON object with the following structure:
{
  "information_dynamics": {"critique": "...", "score": X},
  "subjective_value": {"critique": "...", "score": X},
  "strategic_adaptation": {"critique": "...", "score": X},
  "trajectory_efficiency": {"critique": "...", "score": X}
}
Where X is an integer from 0-10.
\end{verbatim}}

\section{Phase Segmentation, Sample Sizes, and Score Distributions}
\label{app:segmentation}

\label{sec:descriptive_stats}

This appendix reports descriptive statistics for the scoring layers used throughout the paper. We focus on score distributions, scale behavior, and quartile-wise trends, without introducing new modeling results or claims. All scores follow a 0--10 scale unless otherwise noted.

\subsection{Phase-wise Layer 1 (L1) Rubric Scores}

Layer 1 (L1) represents passive scoring of individual replies using atomic dimensions. We report descriptive statistics for L1 dimensions evaluated on single-turn reply annotations across all negotiation phases.

\subsubsection{$Q_1$ ($n = 3,968$)}
\begin{table}[H]
\centering
\begin{tabular}{lcccc}
\hline
Dimension & Mean & Std & Min & Max \\
\hline
Economic Efficacy & 3.08 & 1.15 & 1.0 & 7.0 \\
Strategic Process & 3.28 & 1.16 & 1.0 & 5.3 \\
Argumentation Quality & 3.60 & 1.29 & 1.0 & 6.0 \\
Relational Impact & 4.92 & 0.92 & 1.0 & 6.0 \\
\hline
\end{tabular}
\end{table}

\subsubsection{$Q_2$ ($n = 3,299$)}
\begin{table}[H]
\centering
\begin{tabular}{lcccc}
\hline
Dimension & Mean & Std & Min & Max \\
\hline
Economic Efficacy & 3.78 & 0.87 & 1.0 & 8.0 \\
Strategic Process & 3.88 & 0.79 & 1.0 & 6.3 \\
Argumentation Quality & 4.27 & 0.92 & 1.0 & 6.3 \\
Relational Impact & 5.25 & 0.70 & 1.0 & 6.7 \\
\hline
\end{tabular}
\end{table}

\subsubsection{$Q_3$ ($n = 3,659$)}
\begin{table}[H]
\centering
\begin{tabular}{lcccc}
\hline
Dimension & Mean & Std & Min & Max \\
\hline
Economic Efficacy & 3.98 & 0.93 & 1.0 & 7.7 \\
Strategic Process & 3.94 & 0.75 & 1.0 & 6.7 \\
Argumentation Quality & 4.10 & 0.86 & 1.0 & 6.3 \\
Relational Impact & 5.13 & 0.69 & 1.0 & 6.7 \\
\hline
\end{tabular}
\end{table}

\subsubsection{$Q_4$ ($n = 4,628$)}
\begin{table}[H]
\centering
\begin{tabular}{lcccc}
\hline
Dimension & Mean & Std & Min & Max \\
\hline
Economic Efficacy & 4.09 & 1.32 & 1.0 & 10.0 \\
Strategic Process & 3.95 & 1.05 & 1.0 & 8.7 \\
Argumentation Quality & 3.69 & 1.01 & 1.0 & 6.7 \\
Relational Impact & 5.15 & 0.74 & 1.0 & 7.0 \\
\hline
\end{tabular}
\end{table}

Standard deviations from L1 atomic dimensions indicate meaningful within-phase heterogeneity.

\subsection{Phase-wise Layer 2 (L2) Rubric Scores}

Layer 2 (L2) captures dynamic adaptability through trajectory-level dimensions evaluated on short-horizon continuations ($k=4$ turns). Descriptive statistics for L2 dimensions across phases are shown below.

\subsubsection{$Q_1$ ($n = 3,031$)}
\begin{center}
\begin{tabular}{lcccc}
\hline
Dimension & Mean & Std & Min & Max \\
\hline
Information Dynamics & 5.08 & 0.73 & 2.0 & 7.7 \\
Subjective Value & 5.22 & 0.55 & 1.3 & 7.7 \\
Strategic Adaptation & 4.11 & 0.69 & 1.0 & 7.7 \\
Trajectory Efficiency & 4.38 & 0.80 & 1.3 & 8.7 \\
\hline
\end{tabular}
\end{center}

\subsubsection{$Q_2$ ($n = 2,614$)}
\begin{table}[H]
\centering
\begin{tabular}{lcccc}
\hline
Dimension & Mean & Std & Min & Max \\
\hline
Information Dynamics & 5.12 & 0.71 & 2.0 & 8.0 \\
Subjective Value & 5.36 & 0.55 & 2.3 & 7.7 \\
Strategic Adaptation & 4.35 & 0.77 & 2.0 & 8.3 \\
Trajectory Efficiency & 4.58 & 0.93 & 1.7 & 8.7 \\
\hline
\end{tabular}
\end{table}

\subsubsection{$Q_3$ ($n = 2,420$)}
\begin{table}[H]
\centering
\begin{tabular}{lcccc}
\hline
Dimension & Mean & Std & Min & Max \\
\hline
Information Dynamics & 5.26 & 0.77 & 1.7 & 8.3 \\
Subjective Value & 5.56 & 0.63 & 2.7 & 8.0 \\
Strategic Adaptation & 4.83 & 0.94 & 1.3 & 8.3 \\
Trajectory Efficiency & 5.19 & 1.26 & 1.0 & 9.0 \\
\hline
\end{tabular}
\end{table}

\subsubsection{$Q_4$ ($n = 921$)}
\begin{table}[H]
\centering
\begin{tabular}{lcccc}
\hline
Dimension & Mean & Std & Min & Max \\
\hline
Information Dynamics & 5.40 & 0.82 & 2.3 & 8.3 \\
Subjective Value & 5.71 & 0.68 & 2.3 & 8.0 \\
Strategic Adaptation & 5.08 & 0.95 & 2.0 & 8.3 \\
Trajectory Efficiency & 5.64 & 1.30 & 2.0 & 9.0 \\
\hline
\end{tabular}
\end{table}

\subsection{Layer 1 Scores on Continuation Dataset}

For comparison with Layer 2 trajectory-level evaluation, we also computed Layer 1 atomic dimension scores on the same continuation dataset used for Layer 2 analysis. We report descriptive statistics for L1 dimensions evaluated on single-turn reply annotations from this matched subset.

\subsubsection{$Q_1$ ($n = 3,031$)}
\begin{table}[H]
\centering
\begin{tabular}{lcccc}
\hline
Dimension & Mean & Std & Min & Max \\
\hline
Economic Efficacy & 3.08 & 1.14 & 1.0 & 7.0 \\
Strategic Process & 3.27 & 1.16 & 1.0 & 5.3 \\
Argumentation Quality & 3.60 & 1.29 & 1.0 & 6.0 \\
Relational Impact & 4.91 & 0.92 & 1.3 & 6.0 \\
\hline
\end{tabular}
\end{table}

\subsubsection{$Q_2$ ($n = 2,614$)}
\begin{table}[H]
\centering
\begin{tabular}{lcccc}
\hline
Dimension & Mean & Std & Min & Max \\
\hline
Economic Efficacy & 3.78 & 0.87 & 1.0 & 8.0 \\
Strategic Process & 3.87 & 0.79 & 1.0 & 6.3 \\
Argumentation Quality & 4.26 & 0.93 & 1.0 & 6.3 \\
Relational Impact & 5.24 & 0.72 & 1.0 & 6.7 \\
\hline
\end{tabular}
\end{table}

\subsubsection{$Q_3$ ($n = 2,420$)}
\begin{table}[H]
\centering
\begin{tabular}{lcccc}
\hline
Dimension & Mean & Std & Min & Max \\
\hline
Economic Efficacy & 3.99 & 0.93 & 1.0 & 7.7 \\
Strategic Process & 3.94 & 0.74 & 1.0 & 6.7 \\
Argumentation Quality & 4.11 & 0.86 & 1.0 & 6.3 \\
Relational Impact & 5.13 & 0.69 & 1.0 & 6.7 \\
\hline
\end{tabular}
\end{table}

\newpage
\subsubsection{$Q_4$ ($n = 921$)}
\begin{table}[H]
\centering
\begin{tabular}{lcccc}
\hline
Dimension & Mean & Std & Min & Max \\
\hline
Economic Efficacy & 4.20 & 1.14 & 1.0 & 8.7 \\
Strategic Process & 4.05 & 0.92 & 1.0 & 8.0 \\
Argumentation Quality & 3.81 & 0.88 & 1.0 & 5.7 \\
Relational Impact & 5.17 & 0.64 & 1.0 & 6.7 \\
\hline
\end{tabular}
\end{table}

\section{Full Four-Quartile Results}
\label{app:fourphase}

\begin{figure}[h]
\centering
\includegraphics[width=\linewidth]{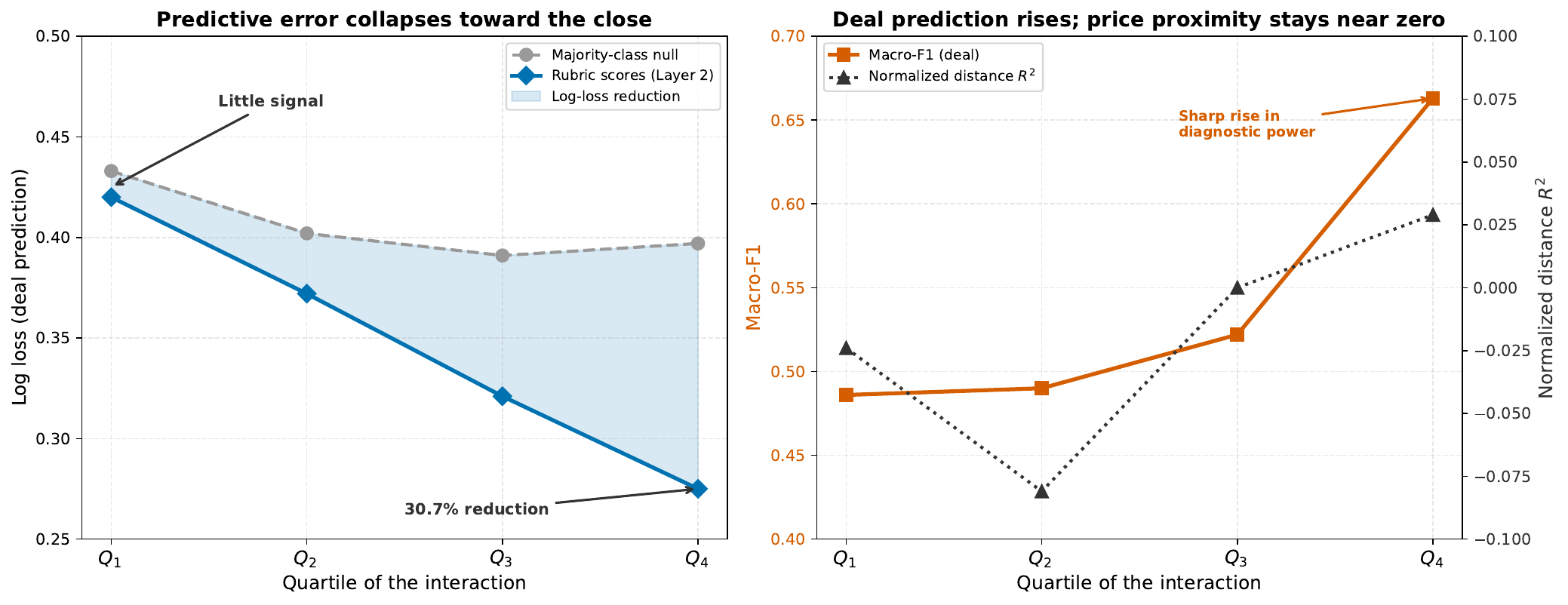}
\caption{\textbf{Position-dependent predictive structure} (Layer 2 rubric scores, GPT-4o mini judge). (Left) Predictive error (Log Loss) collapses from $Q_1$ to $Q_4$; the shaded region is the log-loss reduction over the majority-class null. (Right) Deal prediction (Macro-F1) improves sharply in $Q_4$ while normalized distance prediction ($R^2$) stays near zero; the offline price targets are approximate and leave out non-monetary terms, and the same rubric predicts price once the outcome is exact (\S\ref{sec:l3}).}
\label{fig:phases}
\end{figure}

\begin{table}[H]
\caption{Deal success on offline data (Layer 1). Baseline is majority-class.}
\label{tab:l1}
\centering
\begin{tabular}{llccc}
  \toprule
  Phase & Metric & Baseline & Layer 1 (Ours) & Improvement \\
  \midrule
  \multirow{2}{*}{$Q_1$} & Log Loss $\downarrow$ & 0.497 & $0.494 \pm 0.001$ & $-0.6\%$ \\
                          & Macro F1 $\uparrow$   & 0.445 & $0.445 \pm 0.000$ & $0\%$ \\
  \midrule
  \multirow{2}{*}{$Q_4$} & Log Loss $\downarrow$ & 0.497 & $\mathbf{0.392} \pm 0.010$ & $\mathbf{-21.1\%}$ \\
                          & Macro F1 $\uparrow$   & 0.445 & $\mathbf{0.645} \pm 0.018$ & $\mathbf{+44.9\%}$ \\
  \bottomrule
\end{tabular}
\end{table}

\subsection{Experimental Setup}

Table~\ref{tab:l1l2} in the main text summarizes the matched-subset comparison for $Q_1$ and $Q_4$ phases. Here we provide the full four-phase breakdown and additional analysis.

Both layers are evaluated on the same set of conversations (n=8,986 conversation-phase pairs) with sufficient length to support trajectory-level analysis ($k=4$ turns per phase). Layer~1 scores individual utterances at phase centroids using atomic dimensions (Economic Efficacy, Strategic Process, Argumentation Quality, Relational Impact), while Layer~2 analyzes 4-turn continuation windows using trajectory dimensions (Information Dynamics, Subjective Value, Strategic Adaptation, Trajectory Efficiency). This isolates the effect of evaluation methodology from differences in data distribution.

\subsection{Full Quartile Breakdown}

Tables \ref{tab:xgboost_comparison} and \ref{tab:logreg_comparison} present the full four-phase comparison for XGBoost and Logistic Regression, respectively. The improvement column reports Layer~2's gain over Layer~1 (not over null).

\subsubsection{XGBoost Classifier Results}

\begin{table}[H]
\centering
\small
\begin{tabular}{llccc}
\toprule
\textbf{Quartile} & \textbf{Metric} & \textbf{Layer 1 (Atomic)} & \textbf{Layer 2 (Trajectory)} & \textbf{Improvement} \\
\midrule
\multirow{2}{*}{\textbf{$Q_1$}} & Log Loss $\downarrow$ & 0.432 $\pm$ 0.001 & 0.420 $\pm$ 0.005 & \textbf{-2.8\%} \\
& Macro F1 $\uparrow$ & 0.458 $\pm$ 0.000 & 0.486 $\pm$ 0.020 & \textbf{+6.1\%} \\
\midrule
\multirow{2}{*}{\textbf{$Q_2$}} & Log Loss $\downarrow$ & 0.397 $\pm$ 0.005 & 0.372 $\pm$ 0.007 & \textbf{-6.3\%} \\
& Macro F1 $\uparrow$ & 0.463 $\pm$ 0.000 & 0.490 $\pm$ 0.015 & \textbf{+5.8\%} \\
\midrule
\multirow{2}{*}{\textbf{$Q_3$}} & Log Loss $\downarrow$ & 0.387 $\pm$ 0.005 & 0.321 $\pm$ 0.009 & \textbf{-17.1\%} \\
& Macro F1 $\uparrow$ & 0.465 $\pm$ 0.000 & 0.522 $\pm$ 0.014 & \textbf{+12.3\%} \\
\midrule
\multirow{2}{*}{\textbf{$Q_4$}} & Log Loss $\downarrow$ & 0.375 $\pm$ 0.009 & 0.275 $\pm$ 0.020 & \textbf{-26.7\%} \\
& Macro F1 $\uparrow$ & 0.463 $\pm$ 0.001 & 0.663 $\pm$ 0.038 & \textbf{+43.2\%} \\
\bottomrule
\end{tabular}
\caption{XGBoost: Layer~1 vs.\ Layer~2 on matched conversations. Improvement is Layer~2 over Layer~1. $n$: 3,031 / 2,614 / 2,420 / 921 per phase.}
\label{tab:xgboost_comparison}
\end{table}

\subsubsection{Logistic Regression Results}

\begin{table}[H]
\centering
\small
\begin{tabular}{llccc}
\toprule
\textbf{Quartile} & \textbf{Metric} & \textbf{Layer 1 (Atomic)} & \textbf{Layer 2 (Trajectory)} & \textbf{Improvement} \\
\midrule
\multirow{2}{*}{\textbf{$Q_1$}} & Log Loss $\downarrow$ & 0.432 $\pm$ 0.001 & 0.418 $\pm$ 0.007 & \textbf{-3.2\%} \\
& Macro F1 $\uparrow$ & 0.458 $\pm$ 0.000 & 0.472 $\pm$ 0.008 & \textbf{+3.1\%} \\
\midrule
\multirow{2}{*}{\textbf{$Q_2$}} & Log Loss $\downarrow$ & 0.399 $\pm$ 0.005 & 0.376 $\pm$ 0.006 & \textbf{-5.8\%} \\
& Macro F1 $\uparrow$ & 0.463 $\pm$ 0.000 & 0.482 $\pm$ 0.011 & \textbf{+4.1\%} \\
\midrule
\multirow{2}{*}{\textbf{$Q_3$}} & Log Loss $\downarrow$ & 0.387 $\pm$ 0.004 & 0.324 $\pm$ 0.012 & \textbf{-16.3\%} \\
& Macro F1 $\uparrow$ & 0.465 $\pm$ 0.000 & 0.521 $\pm$ 0.014 & \textbf{+12.0\%} \\
\midrule
\multirow{2}{*}{\textbf{$Q_4$}} & Log Loss $\downarrow$ & 0.366 $\pm$ 0.014 & 0.275 $\pm$ 0.015 & \textbf{-24.9\%} \\
& Macro F1 $\uparrow$ & 0.492 $\pm$ 0.028 & 0.598 $\pm$ 0.046 & \textbf{+21.5\%} \\
\bottomrule
\end{tabular}
\caption{Logistic Regression: Layer~1 vs.\ Layer~2 on matched conversations. Cross-model consistency confirms the gain is from richer features, not model capacity.}
\label{tab:logreg_comparison}
\end{table}

\subsection{Interpretation: Why Trajectory Analysis Matters}

The performance gap between Layer 1 and Layer 2 widens systematically as interactions progress from $Q_1$ to $Q_4$ phases. This phase-dependent divergence reveals that trajectory-level features capture strategic information that is not accessible from individual moves in isolation.

\subsubsection{Limitations of Atomic Scoring}

Layer 1 evaluates each utterance in isolation, which limits its ability to capture trajectory-level strategic failures. This limitation manifests in two critical ways:

\begin{enumerate}
  \item \textbf{Strategic Context Collapse}: A high-scoring individual move (e.g., a well-justified counter-offer) may be strategically catastrophic if deployed at the wrong time. Atomic scoring cannot detect this temporal misalignment because it lacks access to the conversation's dynamic state.
  \item \textbf{Path-Dependent Failures}: Many negotiation failures emerge from accumulated inconsistencies rather than isolated mistakes. For example, an agent might make individually reasonable concessions that collectively reveal its reservation price through the pattern of tapering. Layer 1 cannot detect this information leakage because it evaluates each concession in isolation.
\end{enumerate}

\subsubsection{Trajectory Dimensions Capture Emergent Dynamics}

Layer 2 explicitly measures these higher-order properties through dimensions like \textbf{Strategic Adaptation} (does the agent respond to opponent signals or execute a rigid script?) and \textbf{Trajectory Efficiency} (is the agent converging toward agreement or cycling through redundant arguments?). These dimensions are fundamentally \textbf{non-local}: they require observing state transitions over multiple turns.

The dramatic improvement in the $Q_3$ and $Q_4$ phases confirms that these trajectory-level dimensions become increasingly diagnostic as strategic uncertainty collapses. Notably, the advantage holds consistently across both model families:

\begin{itemize}
  \item \textbf{XGBoost $Q_4$}: 26.7\% log loss reduction, 43.2\% F1 improvement over Layer~1
  \item \textbf{Logistic Regression $Q_4$}: 24.9\% log loss reduction, 21.5\% F1 improvement over Layer~1
\end{itemize}

This cross-model consistency demonstrates that the performance gain stems from richer trajectory-level features (trajectory-level vs. atomic) rather than XGBoost's superior capacity to model non-linear interactions. Even the linear logistic regression model---which cannot capture non-linear feature interactions---shows substantial improvements when given trajectory-level inputs, demonstrating that the rubric-score representations themselves encode strategically relevant information.

\subsection{Implications for Evaluation Design}

The systematic widening of the performance gap from $Q_1$ to $Q_4$ phases reveals a fundamental design principle: evaluation granularity should match strategic granularity. For early-phase diagnosis, where failures are diffuse and context-dependent, Layer 2's multi-turn analysis is essential. For late-phase validation, where a single catastrophic move can collapse an otherwise successful negotiation, even trajectory analysis may be insufficient---motivating escalation to Layer 3's full simulation with observable private variables.

While Layer 2 consistently outperforms Layer 1 on complex negotiations, the layered design remains justified: Layer 1 provides efficient per-utterance diagnostics by evaluating individual replies in their conversational context, making it sufficient for detecting surface-level failures (e.g., hallucinations, toxic behavior, irrational concessions) without requiring multi-turn rollouts. Importantly, Layer 1's atomic scoring protocol evaluates a single agent response given the prior dialogue state, whereas Layer 2 requires scoring entire 4-turn continuation sequences to capture trajectory-level dynamics. While both layers require conversation history as input, Layer 2's trajectory analysis is computationally more expensive due to the longer evaluation window. Nevertheless, Layer 2 remains about 40 times cheaper per trajectory than Layer 3's full Monte Carlo rollouts (see Appendix~\ref{sec:cost_analysis}), making it practical for iterative development while reserving expensive simulation for final validation.

Crucially, the performance gap is not merely a statistical artifact. The fact that trajectory-level features consistently outperform atomic scores shows that our taxonomy captures strategically relevant information that emerges from multi-turn dynamics.

\section{Opponent Archetypes}
\label{app:archetypes}

We define four opponent archetypes to simulate diverse strategic contexts: \emph{Hard Bargainer} (competitive, near-listing reservation), \emph{Cooperative Problem-Solver} (integrative, trades price for terms), \emph{Tit-for-Tat} (reciprocal fairness), and \emph{Naive/Accommodating} (low resistance, flexible reservation). The archetypes are conditioned on hidden traits $z_{\text{opp}}$ (e.g., varying reservation prices, impatience factors) sampled at initialization; to maintain partial observability, these are not revealed to the evaluated agent. The four structurally analogous persuadee archetypes used for Persuasion for Good, with their willingness parameters, are described in Appendix~\ref{sec:p4g_layer3}.

\section{Layer 3 Simulation Protocol}
\label{app:sim}

Each simulation uses the public listing context plus hidden reservation prices and archetypes. GPT-4o mini agents generate self-play rollouts; phase-branched continuations preserve the prefix and sample $K = 3$ continuations per phase point, each yielding a conversation with a single-trajectory outcome ($n = 1{,}376$ conversations from 850 branch prefixes and 252 listings, deal rate 39.4\%; $n = 542$ deal-only conversations). Branches that share a prefix are kept in the same cross-validation fold. Outcomes are computed from agreed terms and the known private variables, and trajectories are scored by the cross-family Gemini judge. Per-layer costs are approximately \$0.003 per reply (Layer 1), \$0.004 per trajectory (Layer 2), and \$0.15 per trajectory (Layer 3); see Appendix~\ref{app:cost}.

\subsection{Notes on Layer 3 Evaluation}

\textbf{Rubric Reuse:} Layer 3 uses the same trajectory-level evaluation rubric as Layer 2, assessing conversations along the dimensions of Information Dynamics, Subjective Value, Strategic Adaptation, and Trajectory Efficiency. The key difference is that Layer 3 applies these rubrics to complete agent-generated simulation rollouts rather than to human-authored continuations.

\textbf{Target Price Specification:} An important methodological distinction exists in how target prices are specified across evaluation layers:

\begin{itemize}
  \item \textbf{Layers 1 \& 2 (CraigslistBargains dataset):} Target prices are derived from the dataset's original annotations. The seller's target is set to the listing price, while the buyer's target is taken from the dataset's provided target price field. These targets serve as approximate guidelines rather than strict reservation prices, as the original human negotiators were allowed to deviate from these targets for subjective reasons or to negotiate non-monetary terms (e.g., free delivery, extra items) that are not captured in the dataset's price-based outcomes.

  \item \textbf{Layer 3 (Controlled Simulation):} We have full control over the scenario construction and thus specify \emph{true reservation prices} for both buyer and seller. These represent hard constraints that agents cannot violate---an agent will strictly reject any deal that falls below (seller) or above (buyer) its reservation price. This removes the target noise present in offline logs, so deal success and target-referenced normalized distance are measured exactly under full observability. Each agent is also assigned a fixed target price, the goal the judge is conditioned on; normalized distance is computed against that target (Appendix~\ref{app:normdist}), while reservation prices only bound which deals are acceptable.
\end{itemize}

\textbf{Judge family:} Substituting a judge from the same model family as the simulated agents (GPT-4o mini or GPT-4.1 mini) lowers normalized-distance $R^2$ relative to the cross-family Gemini judge. The gap is consistent in direction but modest under identical folds and fixed hyperparameters, and the same-family judges remain competitive on deal prediction, so we report it as an observation rather than attribute it to a specific bias mechanism.

\section{Layer 3 Results}
\label{app:l3}

\begin{table}[H]
\caption{Taxonomy validation (Layer 3). Scores aggregated over complete conversations; nested cross-validation with folds grouped by branch prefix ($n = 1{,}376$; 542 deals). Appendix~\ref{app:l3grouped} compares fold protocols.}
\label{tab:l3}
\centering
\begin{tabular}{llccc}
  \toprule
  Target & Metric & Null & Score & vs.\ Null \\
  \midrule
  Deal Success        & Log Loss $\downarrow$ & 0.670 & $0.129 \pm 0.03$ & $-80.8\%$ \\
  Norm.\ Dist.\ (deals) & $R^2$ $\uparrow$     & ---   & $0.213 \pm 0.09$ & --- \\
  Length              & $R^2$ $\uparrow$      & ---   & $0.148 \pm 0.07$ & --- \\
  \bottomrule
\end{tabular}
\end{table}

\paragraph{Dimension redundancy.}
The dimensions are correlated (mean pairwise $r = 0.71$ on offline logs) but not redundant: at $Q_4$ on offline Layer 2 data, the variance beyond the first principal component raises log-loss reduction from 20.5\% to 31.9\%.

\begin{figure}[h]
\centering
\includegraphics[width=\linewidth]{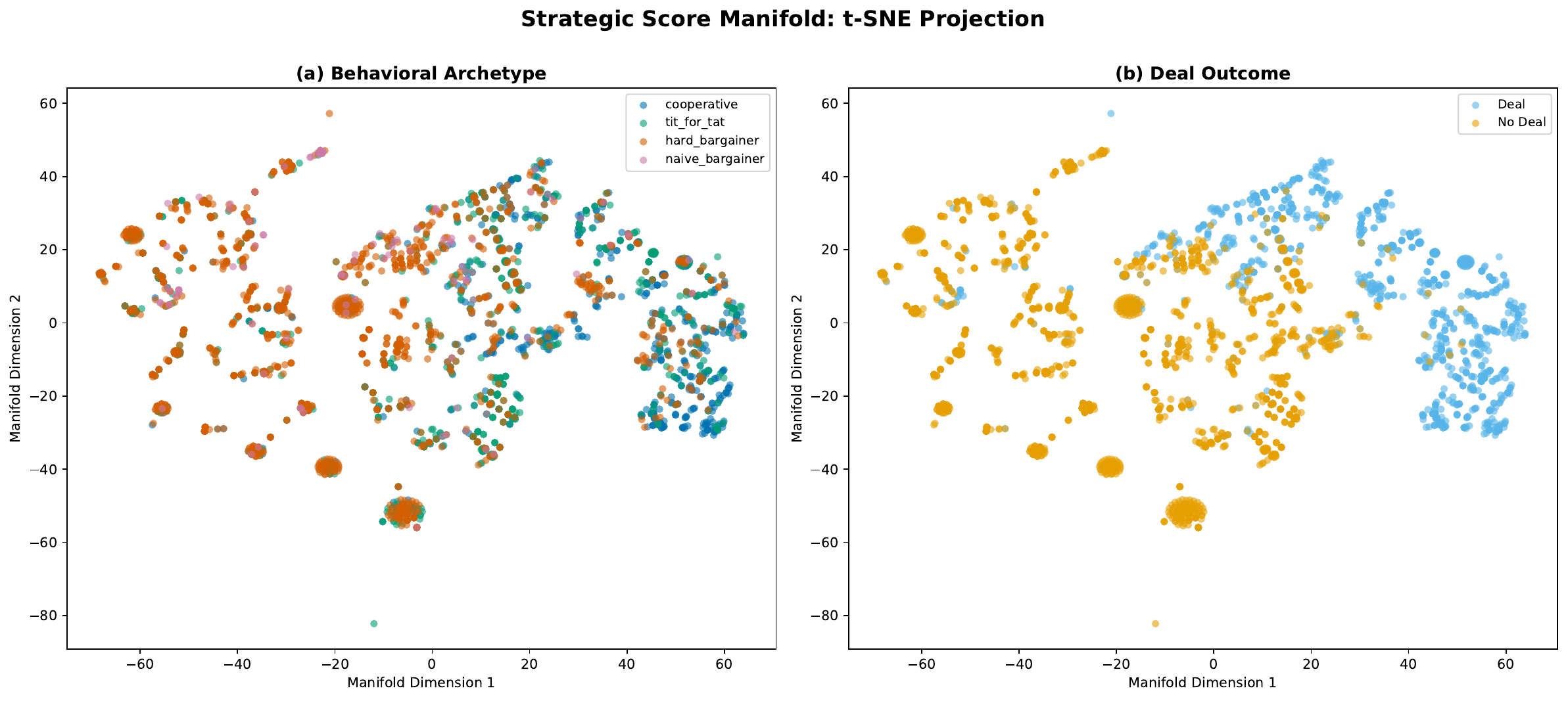}
\caption{t-SNE projection (perplexity $= 30$) of four-dimensional strategic scores. (a) 4 agent archetypes from Layer 3. (b) Same samples by deal outcome reveal outcome-aligned structure.}
\label{fig:tsne}
\end{figure}

\paragraph{Agent discrimination.}
Figure~\ref{fig:tsne} projects the four-dimensional score vectors via t-SNE, revealing geometric structure aligned with both strategic identity and negotiation outcome. Cooperative and Hard Bargainer agents concentrate in opposing regions of the manifold (a), while Tit-for-Tat agents distribute near whichever archetype they mirror in each dialogue---evidence that the taxonomy captures realized negotiation behavior rather than just assigned policy labels. An isolated cluster groups Hard Bargainer agents alongside Tit-for-Tat agents that converged on aggressive counter-tactics, and this cluster maps exclusively to failed negotiations in (b). The same embedding colored by deal outcome (b) confirms that the score space induces an interpretable geometry that separates functional negotiation states.

\paragraph{Noise in offline targets.}
CraigslistBargains targets are approximate rather than binding: workers may deviate, and non-monetary terms (e.g., delivery, bundles) \citep{he2018decoupling} affect value but are not reflected in prices. This introduces measurement noise that decouples normalized distance from what the negotiators actually achieved, yielding $R^2 \approx 0$ in offline logs. In Layer 3 the targets are fixed by construction and every term of the agreement is recorded, so normalized distance is measured without this noise and becomes predictable ($R^2 = 0.21$). Normalized distance is target-referenced: it measures attainment of the price goal the judge is conditioned on. Surplus measured against the hidden reservation price (the buyer's share of the bargaining zone) is not predicted by rubric scores ($R^2 \approx 0$ under any normalization), as expected for a quantity defined by private values that are unobservable from the dialogue (Appendix~\ref{app:normdist}).

\subsection{Aggregated Layer 3 (L3) Rubric Scores}

Layer 3 scores represent trajectory-level rubric-score representations. Statistics are computed over $n = 2{,}752$ role-level observations (buyer and seller scorings) across 1,376 simulation trajectories.

\begin{table}[H]
\centering
\begin{tabular}{lcccc}
\hline
Dimension & Mean & Std & Min & Max \\
\hline
Information Dynamics & 3.61 & 2.04 & 0.0 & 9.0 \\
Subjective Value & 4.06 & 1.65 & 0.7 & 8.7 \\
Strategic Adaptation & 3.62 & 2.37 & 0.0 & 9.0 \\
Trajectory Efficiency & 3.79 & 2.51 & 0.0 & 10.0 \\
\hline
\end{tabular}
\end{table}

All aggregated L3 dimensions exhibit substantial variance and span a broad portion of the available scale, with no evidence of ceiling effects or score collapse. Dispersion is comparable across dimensions, supporting their use as balanced trajectory-level rubric-score representations for full-dialogue evaluation.

\subsection{Complete Training Output}
\label{sec:layer3_training}
This appendix presents the complete output from our criterion-validity analysis on Layer 3 (conversation-level evaluation). We trained XGBoost, Logistic Regression, and Linear Regression models on rubric scores aggregated over complete conversations to predict negotiation outcomes. All models use nested cross-validation with folds grouped by branch prefix ($n = 1{,}376$ conversations; 542 deals); Appendix~\ref{app:l3grouped} compares fold protocols.

\subsubsection{XGBoost Models}
\begin{table}[H]
\centering
\begin{tabular}{lcccc}
\toprule
\textbf{Target} & \textbf{d} & \textbf{lr} & \textbf{n} & \textbf{Performance} \\
\midrule
Deal Success & 9 & 0.032 & 292 & LL: 0.129$\pm$0.030, F1: 0.959$\pm$0.013 \\
Norm.\ Dist.\ (deals) & 5 & 0.194 & 131 & $R^2$: 0.213 $\pm$ 0.087 \\
Dialogue Length & 3 & 0.014 & 371 & $R^2$: 0.148 $\pm$ 0.066 \\
\bottomrule
\end{tabular}
\caption{Layer 3 XGBoost hyperparameters and CV performance. Deal and Length trained on all conversations ($n=1{,}376$); Norm.\ Dist.\ on deal-only ($n=542$). Nested CV, folds grouped by branch prefix.}
\label{tab:l3_xgboost}
\end{table}

\newpage
\subsubsection{Logistic Regression (Deal Prediction)}
\begin{table}[H]
\centering
\begin{tabular}{l}
\toprule
\textbf{Performance} \\
\midrule
CV Log Loss: 0.131 $\pm$ 0.031 \\
CV Macro F1: 0.959 $\pm$ 0.011 \\
Null Log Loss (base rate): 0.670 \\
Improvement: 80.4\% \\
\bottomrule
\end{tabular}
\caption{Layer 3 Logistic Regression performance for deal prediction.}
\label{tab:l3_logistic}
\end{table}

\subsubsection{Linear Regression Models}
\begin{table}[H]
\centering
\begin{tabular}{ll}
\toprule
\textbf{Target} & \textbf{Performance} \\
\midrule
Norm.\ Dist.\ (deals) & $R^2$: 0.167 $\pm$ 0.098 \\
Dialogue Length & $R^2$: 0.063 $\pm$ 0.035 \\
\bottomrule
\end{tabular}
\caption{Layer 3 Linear Regression CV performance. Norm.\ Dist.\ on deal-only ($n=542$); Dialogue Length on all ($n=1{,}376$).}
\label{tab:l3_linear}
\end{table}

\section{Computational Cost}
\label{app:cost}

\label{sec:cost_analysis}

This appendix provides a detailed breakdown of the computational costs incurred during evaluation. All costs are reported in USD based on \texttt{GPT-4o mini} pricing at the time of experimentation.

\subsection{Cost Summary by Layer}

\begin{table}[H]
\centering
\begin{tabular}{lccc}
\toprule
\textbf{Layer} & \textbf{Approx. Cost} & \textbf{Trajectories Scored} & \textbf{Cost per Trajectory} \\
\midrule
Layer 1 (Passive) & \$20 & 6{,}682 & \$0.003 \\  
Layer 2 (Trajectory) & \$17 & 4{,}628 & \$0.004 \\
Layer 3 (Simulation) & \$206 & 1{,}376 & \$0.15 \\
\bottomrule
\end{tabular}
\caption{Approximate API costs for full dataset evaluation by layer.}
\label{tab:cost_summary}
\end{table}

\subsection{Cost Drivers and Experimental Constraints}

\paragraph{Layer 1.} Single-reply scoring requires one LLM call per utterance, with input context comprising the conversation history and rubric ($\approx$2,000--4,000 tokens per call). The atomic rubric produces four dimension scores per reply.

\paragraph{Layer 2.} Trajectory scoring evaluates four-turn windows, requiring longer input contexts ($\approx$3,500--6,000 tokens) but fewer total calls due to windowed sampling. The apparent cost parity with Layer~1 reflects dataset filtering: short conversations are excluded, and we do not generate agent-conditioned continuations against opponent archetypes---a step that would substantially increase Layer~2 cost in the intended deployment.

\paragraph{Layer 3.} Monte Carlo rollouts constitute the dominant cost driver. Each rollout requires:
\begin{itemize}
  \item Initialization of agent and opponent with archetype-conditioned prompts
  \item Multi-turn generation until termination (average 8--12 turns per conversation)
  \item Trajectory-level rubric scoring of the completed interaction
\end{itemize}
With $K=3$ rollouts per state across four opponent archetypes, cost scales combinatorially. The per-conversation cost is \$0.15, including full rubric scoring.

\subsection{Projected Costs for Full Deployment}

In a production instantiation where Layer~2 performs short-horizon rollouts (rather than sampling from offline logs), the cost structure inverts:
\begin{itemize}
  \item \textbf{Layer 1}: $O(n)$ in dataset size, cheapest at scale
  \item \textbf{Layer 2}: $O(n \times k \times a)$ where $k$ is rollout horizon and $a$ is archetype count
  \item \textbf{Layer 3}: $O(n \times T \times K \times a)$ where $T$ is average conversation length, $K$ represents branch simulations per phase
\end{itemize}
Practitioners should select evaluation depth based on diagnostic requirements rather than apparent experimental costs, as reported figures reflect constrained experimental design rather than production scaling.

\subsection{Cost Comparison with Alternative Approaches}

For context, we compare against the cost of alternative evaluation strategies:
\begin{itemize}
  \item \textbf{Human expert annotation}: Estimated at \$5--\$15 per trajectory for trained annotators, requiring 2--3 annotators for inter-rater reliability. A comparable 1,376-trajectory evaluation would cost \$13{,}800--\$61{,}900.
  \item \textbf{Full end-to-end simulation} (cf. Cicero~\citep{bakhtin2022cicero}): Requires thousands of self-play games with multiple agents; prohibitive for iterative development.
  \item \textbf{Preference-based LLM judge calibration}: Requires collecting human judgments for each new domain; costs scale with domain diversity.
\end{itemize}
Our framework's primary cost advantage is \emph{domain portability}: the same evaluation infrastructure applies to new domains with only rubric substitution, whereas preference-based approaches require fresh annotation campaigns for each deployment context.

\section{Outcome Variable Definitions}
\label{app:normdist}

\label{sec:outcome_defs}

This appendix provides formal definitions for the outcome variables used in the criterion-validity test. We distinguish between variables computed from offline logs (Layers~1--2) and variables computed from controlled simulation (Layer~3).

\subsection{Deal Success}

A binary indicator $y_{\text{deal}} \in \{0, 1\}$ reflecting whether the interaction terminated in agreement. For negotiation, this is determined by explicit acceptance of a price; for persuasion, by an explicit commitment to donate. In the CraigslistBargains dataset, deal success is provided as metadata; in Layer~3 simulation, it is determined programmatically by the simulator's commitment/agreement detection logic with 3-way majority voting.

\subsection{Normalized Distance}

For negotiation, outcome quality is measured by \textbf{Normalized Distance}, a target price proximity metric that captures how close the agreed price falls to the evaluated party's target price, normalized by the gap between the listing price and that target:
\[
d_{\text{norm}} = \frac{|p_{\text{agreed}} - p_{\text{target}}|}{|p_{\text{listing}} - p_{\text{target}}|}
\]
This metric is symmetric---it measures proximity to the target price regardless of direction---and is defined only for completed deals; for non-deals, no distance is defined. It is target-referenced rather than reservation-referenced: it measures attainment of the price goal the judge is conditioned on, not the share of the bargaining zone captured (Appendix~\ref{app:l3}). On CraigslistBargains the metric is computed for the buyer, whose target is recorded in the dataset; the seller's target coincides with the listing price, which makes the seller's denominator degenerate. Measurement noise in offline targets is discussed in Appendix~\ref{app:l3}.

For persuasion, $U_{\text{persuader}} = d$ (donation amount) and $U_{\text{persuadee}} = \alpha \cdot d$ where $\alpha$ is a warm-glow factor, reflecting the persuadee's intrinsic benefit from prosocial behavior.

\subsection{Dialogue Length}

The number of alternating utterance pairs before termination. Shorter dialogues that achieve equivalent outcomes indicate higher efficiency. In Layer~3 simulation, conversations are capped at 20 turns to prevent infinite loops; a stall detection mechanism terminates conversations exhibiting farewell patterns or repetitive exchanges before the hard cap.

\section{Hyperparameters}
\label{app:hyper}

\label{sec:hyperparams}

\subsection{Optimization Protocol}

Hyperparameters were selected using Bayesian optimization with 250 trials per configuration under 5-fold cross-validation. Headline comparisons use nested cross-validation (an inner 5-fold search inside each of 5 outer folds, scored once on the outer test fold), and the main text cites the outer-fold value. The per-phase tables in the other appendices report the selection-fold score; Appendix~\ref{app:nestedcv} gives both side by side, and they differ by at most 2.5 points of log-loss reduction for $n \geq 1{,}000$ and up to 7 points at $n \approx 135$. For XGBoost, we optimized \texttt{max\_depth}, \texttt{learning\_rate}, and \texttt{n\_estimators}. Linear and Logistic Regression models used default sklearn parameters.

For each phase-target combination, we conducted independent optimization runs and selected the configuration achieving the best cross-validated performance. For classification tasks, we selected by Log Loss as the primary metric; when multiple runs achieved the same or very similar Log Loss, we used Macro F1 as a secondary criterion, followed by model complexity tie-breakers. For regression tasks, we selected by highest $R^2$, followed by model complexity tie-breakers when $R^2$ values were equivalent. Complexity tie-breakers were applied in order: (1) lowest \texttt{max\_depth}, (2) fewest \texttt{n\_estimators}, (3) lowest cross-validation variance. This ensures reproducible selection while favoring simpler, more generalizable models. For classification, this accounts for both calibration quality (Log Loss) and task performance (Macro F1).

\subsection{Layer 1: Passive Scoring (Reply-Level Evaluation)}

\begin{table}[!ht]
\centering
\small
\begin{tabular}{llcccl}
\toprule
\textbf{Quartile} & \textbf{Target} & \textbf{d} & \textbf{lr} & \textbf{n} & \textbf{Performance} \\
\midrule
$Q_1$ & Deal & 2 & 0.128 & 300 & LL: 0.494$\pm$0.002, F1: 0.445 \\
& Dist. & 2 & 0.005 & 58 & $R^2$: $-0.031\pm0.045$ \\
& Len. & 3 & 0.010 & 385 & $R^2$: $0.044\pm0.023$ \\
\midrule
$Q_2$ & Deal & 7 & 0.047 & 119 & LL: 0.395$\pm$0.006, F1: 0.463 \\
& Dist. & 1 & 0.005 & 50 & $R^2$: $-0.041\pm0.053$ \\
& Len. & 4 & 0.010 & 262 & $R^2$: $0.040\pm0.016$ \\
\midrule
$Q_3$ & Deal & 2 & 0.067 & 63 & LL: 0.396$\pm$0.006, F1: 0.462 \\
& Dist. & 1 & 0.014 & 50 & $R^2$: $-0.033\pm0.044$ \\
& Len. & 1 & 0.025 & 342 & $R^2$: $0.016\pm0.010$ \\
\midrule
$Q_4$ & Deal & 10 & 0.040 & 240 & LL: 0.392$\pm$0.010, F1: 0.645$\pm$0.018 \\
& Dist. & 1 & 0.027 & 91 & $R^2$: $0.016\pm0.020$ \\
& Len. & 2 & 0.021 & 267 & $R^2$: $0.034\pm0.007$ \\
\bottomrule
\end{tabular}
\caption{Layer 1 hyperparameters and CV performance. d=\texttt{max\_depth}, n=\texttt{n\_estimators}, LL=Log Loss, F1=Macro F1, Dist.=Buyer Normalized Distance, Len.=Dialogue Length.}
\label{tab:layer1_hyperparams}
\end{table}

\noindent\textbf{Key Observations:} Deal prediction complexity peaks at $Q_4$ (\texttt{max\_depth}=10, LL: 0.392, F1: 0.645). Normalized distance converged to shallow trees with $R^2$ near zero, consistent with noisy labels (\S\ref{sec:l3}; Appendix~\ref{app:l3}).

\subsection{Layer 2: Trajectory-Level Evaluation}

\begin{table}[!ht]
\centering
\small
\begin{tabular}{llcccl}
\toprule
\textbf{Quartile} & \textbf{Target} & \textbf{d} & \textbf{lr} & \textbf{n} & \textbf{Performance} \\
\midrule
$Q_1$ & Deal & 10 & 0.158 & 92 & LL: 0.420$\pm$0.006, F1: 0.486$\pm$0.020 \\
& Dist. & 1 & 0.006 & 50 & $R^2$: $-0.024\pm0.031$ \\
& Len. & 4 & 0.024 & 139 & $R^2$: $0.089\pm0.026$ \\
\midrule
$Q_2$ & Deal & 6 & 0.245 & 126 & LL: 0.372$\pm$0.007, F1: 0.490$\pm$0.015 \\
& Dist. & 1 & 0.005 & 50 & $R^2$: $-0.081\pm0.091$ \\
& Len. & 3 & 0.020 & 127 & $R^2$: $0.090\pm0.021$ \\
\midrule
$Q_3$ & Deal & 7 & 0.123 & 213 & LL: 0.321$\pm$0.010, F1: 0.522$\pm$0.028 \\
& Dist. & 2 & 0.015 & 67 & $R^2$: $0.000\pm0.012$ \\
& Len. & 1 & 0.135 & 91 & $R^2$: $0.093\pm0.033$ \\
\midrule
$Q_4$ & Deal & 2 & 0.038 & 199 & LL: 0.278$\pm$0.038, F1: 0.663$\pm$0.038 \\
& Dist. & 1 & 0.027 & 56 & $R^2$: $0.029\pm0.030$ \\
& Len. & 1 & 0.065 & 68 & $R^2$: $0.015\pm0.031$ \\
\bottomrule
\end{tabular}
\caption{Layer 2 hyperparameters and CV performance. Abbreviations as in Table~\ref{tab:layer1_hyperparams}.}
\label{tab:layer2_hyperparams}
\end{table}

\noindent\textbf{Key Observations:} The selected hyperparameters show that trajectory-level evaluation achieves stronger deal prediction performance than passive reply-level scoring (Layer 1) across all phases, with Log Loss improvements ranging from 5.8\% ($Q_2$) to 29.1\% ($Q_4$). Deal prediction requires moderate to high complexity (\texttt{max\_depth}=2--10), with higher complexity in earlier phases ($Q_1$: \texttt{max\_depth}=10, $Q_2$: \texttt{max\_depth}=6) and Macro F1 values improving from 0.486 ($Q_1$) to 0.663 ($Q_4$). Normalized distance predictions show emergence of a weak positive signal in the $Q_4$ phase ($R^2$: 0.029). Dialogue length prediction achieves consistent performance ($R^2 \approx 0.09$) across $Q_1$, $Q_2$, and $Q_3$ phases.

\subsection{Layer 3: Full Observability (Conversation-Level Evaluation)}

Layer 3 evaluates predictive power when rubric scores are computed over each complete conversation, representing full observability of the negotiation trajectory. Unlike Layers 1 and 2, this analysis uses conversation-level scores rather than quartile-specific scores. Results use nested cross-validation with folds grouped by branch prefix ($n = 1{,}376$; 542 deals).

\begin{table}[!ht]
\centering
\small
\begin{tabular}{lcccl}
\toprule
\textbf{Target} & \textbf{d} & \textbf{lr} & \textbf{n} & \textbf{Performance} \\
\midrule
Deal Success & 9 & 0.032 & 292 & LL: 0.129$\pm$0.030, F1: 0.959$\pm$0.013 \\
Norm.\ Dist.\ (deals) & 5 & 0.194 & 131 & $R^2$: $0.213\pm0.087$ \\
Dialogue Length & 3 & 0.014 & 371 & $R^2$: $0.148\pm0.066$ \\
\bottomrule
\end{tabular}
\caption{Layer 3 hyperparameters and CV performance. Abbreviations as in Table~\ref{tab:layer1_hyperparams}.}
\label{tab:layer3_hyperparams}
\end{table}

\noindent\textbf{Key Observations:} Conversation-level aggregation substantially outperforms the best phase-specific evaluation from Layer 2. Deal prediction (Log Loss: 0.129, Macro F1: 0.959) substantially outperforms Layer 2's best (Log Loss: 0.278, F1: 0.663, from $Q_4$ phase). Normalized Distance on deals reaches $R^2$: 0.21, compared to near-zero in offline data. Dialogue Length improves from $R^2$: 0.093 (Layer 2 best) to 0.15.

\section{Robustness Checks}
\label{app:robust}

This appendix reports four further checks: an evaluation protocol in which model selection and reporting use different folds; folds that keep simulation branches sharing a prefix together; a test of the position-dependent coefficients on a fixed cohort; and controls for the judge reading an outcome already expressed in the window.

\subsection{Selection-Fold versus Outer-Fold Estimates}
\label{app:nestedcv}

Every row reruns the paper's pipeline (XGBoost on the four rubric dimensions plus pairwise products, Optuna with 250 trials, stratified 5-fold inner search) in two ways. \emph{Selection CV} is the best trial's own cross-validation score. \emph{Outer CV} is nested: the search runs inside each of five outer training folds and the chosen model is scored once on the held-out outer fold; the mean and standard deviation over outer folds are shown, with the null log loss taken from the training-fold base rate. The last column is an untuned logistic regression on the same outer folds, which has no selection step to be optimistic about. The strategic--generic ordering is unchanged in every comparison; the selection-fold optimism is small where $n$ is large and visible only in the 135-window persuasion $Q_4$.

\begin{table}[H]
\centering
\small
\resizebox{\linewidth}{!}{%
\begin{tabular}{llcrrrrr}
\toprule
Data, judge & Rubric & Quartile & $n$ & Selection CV & Outer CV & Outer Macro-F1 & Logistic \\
 & & & & LL red.\ (\%) & LL red.\ (\%) & & LL red.\ (\%) \\
\midrule
Negotiation L2 $Q_4$, GPT-5 & strategic & $Q_4$ & 1,426 & 39.8 & 39.3 $\pm$ 3.8 & 0.706 & 31.2 \\
Negotiation L2 $Q_4$, GPT-5 & generic & $Q_4$ & 1,426 & 5.3 & 4.3 $\pm$ 4.0 & 0.496 & 4.9 \\
Negotiation L2 $Q_4$, GPT-4o mini & strategic & $Q_4$ & 1,426 & 35.9 & 33.5 $\pm$ 5.2 & 0.681 & 33.8 \\
Negotiation L2 $Q_4$, GPT-4o mini & generic & $Q_4$ & 1,426 & 22.9 & 22.0 $\pm$ 3.3 & 0.710 & 21.3 \\
Persuasion L2, GPT-5 & strategic & $Q_1$ & 1,016 & 1.5 & 0.7 $\pm$ 1.1 & 0.424 & 0.8 \\
Persuasion L2, GPT-5 & strategic & $Q_2$ & 1,016 & 6.3 & 5.0 $\pm$ 3.4 & 0.478 & 5.7 \\
Persuasion L2, GPT-5 & strategic & $Q_3$ & 1,016 & 13.0 & 11.9 $\pm$ 2.0 & 0.601 & 12.9 \\
Persuasion L2, GPT-5 & strategic & $Q_4$ & 135 & 32.0 & 27.0 $\pm$ 12.2 & 0.718 & 27.3 \\
Persuasion L2, GPT-5 & generic & $Q_1$ & 1,016 & 0.2 & -0.2 $\pm$ 1.2 & 0.424 & -0.0 \\
Persuasion L2, GPT-5 & generic & $Q_2$ & 1,016 & 1.0 & 1.0 $\pm$ 0.8 & 0.424 & 0.5 \\
Persuasion L2, GPT-5 & generic & $Q_3$ & 1,016 & 3.2 & 2.9 $\pm$ 2.4 & 0.488 & 2.6 \\
Persuasion L2, GPT-5 & generic & $Q_4$ & 135 & 2.1 & -2.2 $\pm$ 12.2 & 0.428 & -3.0 \\
Persuasion L2, GPT-4o mini & strategic & $Q_1$ & 1,014 & 1.3 & 0.8 $\pm$ 1.7 & 0.437 & 1.4 \\
Persuasion L2, GPT-4o mini & strategic & $Q_2$ & 1,016 & 9.6 & 9.1 $\pm$ 2.4 & 0.550 & 10.1 \\
Persuasion L2, GPT-4o mini & strategic & $Q_3$ & 1,015 & 18.2 & 17.1 $\pm$ 2.3 & 0.637 & 18.5 \\
Persuasion L2, GPT-4o mini & strategic & $Q_4$ & 134 & 27.3 & 20.4 $\pm$ 24.4 & 0.686 & 22.1 \\
Persuasion L1, GPT-4o mini & strategic & $Q_1$ & 1,015 & 0.3 & -0.2 $\pm$ 0.3 & 0.424 & -0.3 \\
Persuasion L1, GPT-4o mini & strategic & $Q_2$ & 1,016 & 3.0 & 3.0 $\pm$ 1.4 & 0.424 & 3.0 \\
Persuasion L1, GPT-4o mini & strategic & $Q_3$ & 1,016 & 7.4 & 6.0 $\pm$ 4.1 & 0.477 & 5.9 \\
Persuasion L1, GPT-4o mini & strategic & $Q_4$ & 1,014 & 10.3 & 8.7 $\pm$ 3.0 & 0.588 & 12.6 \\
\bottomrule
\end{tabular}}
\caption{Headline classifiers under selection-fold and nested (outer-fold) estimation. LL red.: log-loss reduction over the base-rate null.}
\label{tab:nestedcv}
\end{table}

\subsection{Layer 3 with Grouped Folds}
\label{app:l3grouped}

The simulation branches $K = 3$ continuations from each quartile point of a baseline rollout, so continuations that share a prefix are near-duplicates for the first part of the conversation. The result file holds 1,376 conversations from 850 branch prefixes (587 single baselines and 263 prefixes with three branches) over 252 listings, each scored from the buyer's and the seller's side. All rows use nested cross-validation (Appendix~\ref{app:nestedcv}) and differ only in how the outer folds are drawn. Keeping each prefix's branches in one fold leaves deal prediction unchanged. Holding out whole listings is the strict test of transfer to new scenarios: deal prediction holds, normalized distance does not. Scoring both sides of each conversation, with the conversation kept in one fold, gives $R^2 = 0.25$ for normalized distance. Length counts the exchanges after the branch point for branched rollouts and the whole conversation for baselines, so it is a coarser target here than in the offline data.

\begin{table}[H]
\centering
\resizebox{\linewidth}{!}{%
\begin{tabular}{lcccccc}
\toprule
Fold protocol & $n$ (all / deals) & Deal LL & Deal LL red. & Deal Macro-F1 & Norm.\ Dist.\ $R^2$ & Length $R^2$ \\
\midrule
Random folds & 1,376 / 542 & $0.129$ & $80.8\% \pm 5.4$ & $0.960$ & $0.133 \pm 0.196$ & $0.157 \pm 0.050$ \\
Grouped by branch prefix & 1,376 / 542 & $0.129$ & $80.8\% \pm 4.5$ & $0.959$ & $0.213 \pm 0.087$ & $0.148 \pm 0.066$ \\
Grouped by scenario (listing) & 1,376 / 542 & $0.172$ & $74.4\% \pm 17.6$ & $0.952$ & $-0.040 \pm 0.122$ & $0.045 \pm 0.094$ \\
Both roles, grouped by conversation & 2,752 / 1,084 & $0.159$ & $76.3\% \pm 2.3$ & $0.938$ & $0.250 \pm 0.020$ & $0.154 \pm 0.020$ \\
\bottomrule
\end{tabular}}
\caption{Layer 3 under four fold protocols, nested CV, Gemini judge. LL red.: log-loss reduction over the training-fold base rate; $n$ is conversations (buyer-side scorings) except the last row, which uses 2,752 role-level rows.}
\label{tab:l3grouped}
\end{table}

\subsection{Position-Dependent Coefficients on a Common Cohort}
\label{app:cohort}

Standardized logistic-regression coefficients per quartile on the Persuasion for Good data, GPT-4o mini judge, fit (a) on every row available in each quartile and (b) only on the conversations present in all four quartiles. Intervals are 95\% percentile intervals from 1,000 conversation-level bootstrap resamples; the last column is the $Q_4$ coefficient minus its peak among $Q_1$--$Q_3$, starred when the interval excludes zero. At Layer 1 the common cohort is nearly the full set, and the Appeal Quality reversal ($+0.30$ in $Q_3$ to $-0.40$ in $Q_4$) holds with an interval well clear of zero. At Layer 2 the common cohort is the 133 conversations long enough to have a $Q_4$ window; the late strengthening of the negative Information Dynamics coefficient survives there, while the other three dimensions keep their sign but not their precision.

\begin{table}[H]
\centering
\small
\begin{tabular}{lrrrrl}
\toprule
Dimension & $Q_1$ & $Q_2$ & $Q_3$ & $Q_4$ & $Q_4 -$ peak [95\% CI] \\
\midrule
\multicolumn{6}{l}{\emph{Layer 1 (single replies), all rows: $n$ = 1,015 / 1,016 / 1,016 / 1,014}} \\
Commit.\ Advancement & $-0.02$ & $+0.35$ & $+0.30$ & $+0.48$ & $+0.12$ [-0.17, +0.43] \\
Objection Handling & $-0.19$ & $-0.26$ & $-0.74$ & $-1.03$ & $-0.84$ [-1.31, -0.38]$^*$ \\
Appeal Quality & $+0.17$ & $+0.11$ & $+0.29$ & $-0.40$ & $-0.69$ [-1.04, -0.35]$^*$ \\
Rapport \& Reactance & $+0.24$ & $+0.33$ & $+0.75$ & $+1.44$ & $+0.69$ [+0.37, +1.00]$^*$ \\
\midrule
\multicolumn{6}{l}{\emph{Layer 1 (single replies), common cohort: $n$ = 1,013 / 1,013 / 1,013 / 1,013}} \\
Commit.\ Advancement & $-0.02$ & $+0.38$ & $+0.29$ & $+0.48$ & $+0.10$ [-0.21, +0.41] \\
Objection Handling & $-0.20$ & $-0.26$ & $-0.73$ & $-1.03$ & $-0.83$ [-1.27, -0.40]$^*$ \\
Appeal Quality & $+0.17$ & $+0.11$ & $+0.30$ & $-0.40$ & $-0.70$ [-1.07, -0.35]$^*$ \\
Rapport \& Reactance & $+0.25$ & $+0.32$ & $+0.74$ & $+1.44$ & $+0.70$ [+0.41, +1.03]$^*$ \\
\midrule
\multicolumn{6}{l}{\emph{Layer 2 (4-turn windows), all rows: $n$ = 1,014 / 1,016 / 1,015 / 134}} \\
Info.\ Dynamics & $-0.14$ & $-0.34$ & $-0.61$ & $-0.87$ & $-0.73$ [-1.36, -0.05]$^*$ \\
Relational Capital & $+0.14$ & $+0.19$ & $+0.67$ & $+0.50$ & $-0.16$ [-0.79, +0.63] \\
Strategic Adapt. & $+0.07$ & $+0.37$ & $+0.20$ & $+0.96$ & $+0.58$ [-0.31, +1.52] \\
Traj.\ Efficiency & $+0.30$ & $+0.66$ & $+1.03$ & $+1.05$ & $+0.02$ [-0.70, +0.76] \\
\midrule
\multicolumn{6}{l}{\emph{Layer 2 (4-turn windows), common cohort: $n$ = 133 / 133 / 133 / 133}} \\
Info.\ Dynamics & $+0.04$ & $-0.35$ & $-0.37$ & $-0.87$ & $-0.91$ [-1.67, -0.11]$^*$ \\
Relational Capital & $+0.17$ & $+0.10$ & $+0.50$ & $+0.51$ & $+0.00$ [-0.67, +0.81] \\
Strategic Adapt. & $-0.14$ & $+1.05$ & $-0.13$ & $+0.95$ & $-0.10$ [-1.17, +1.04] \\
Traj.\ Efficiency & $+0.41$ & $-0.10$ & $+0.48$ & $+1.05$ & $+0.57$ [-0.22, +1.39] \\
\bottomrule
\end{tabular}
\caption{Per-quartile logistic coefficients (donation) on all rows and on the common cohort, Persuasion for Good.}
\label{tab:cohort}
\end{table}

\subsection{Outcome Cues and Counterpart Turns in Layer 2 Windows}
\label{app:cues}

All rows use the 1,426 $Q_4$ windows of the GPT-5 headline comparison, rebuilt from the dialogue logs (four messages, buyer first), the strategic rubric, and nested cross-validation as in Appendix~\ref{app:nestedcv}. Rescoring passes use GPT-5 at low reasoning effort, one call per window; the counterpart-masking pass is repeated with GPT-4o mini against that judge's own unmasked scores.

\emph{Agreement flags.} Two labellers mark each message in a window as an explicit acceptance, an explicit terminal refusal, or neither. The regex labeller matches ``deal'', ``sold'', ``I'll take it'' and similar (a deal word inside a question is not an acceptance; a ``too low'' that carries a counter-offer is a bargaining move, not a refusal); it flags 1,062 of the 5,704 messages. The GPT-4o mini labeller sees the window with its history and labels every message in one call; it flags 1,914 messages, with regex recall 0.45 and precision 0.81 against it (Cohen's $\kappa = 0.45$). The disagreement is mostly short closings the regex does not list (``fair enough'', ``see you at 5'') and conditional phrasings the model reads as acceptance. Flags enter a logistic or XGBoost model as two binary features per window (accept, refuse), alone and alongside the rubric scores.

\emph{Anchor rewrite.} The Trajectory Efficiency 9--10 anchor (``minimal steps to maximum convergence, moves straight to the Pareto frontier'') is replaced by process wording (every turn introduces a term, tests a constraint or narrows the open issues), and the strong calibration continuation that ends ``Deal.'' is replaced by one ending on an open counter-offer. Nothing else in the prompt changes.

\emph{Pre-commitment windows.} Each window is cut before its first commitment message. With the regex alone, 806 windows are cut and 177 are left with fewer than two messages and dropped, leaving 1,249. With the earlier of the regex and the GPT-4o mini label, 1,255 are cut and 454 dropped, leaving 972 (411 of two messages, 390 of three, 171 intact). Surviving windows are rescored with the original rubric and compared with the original scores restricted to the same windows and with a TF-IDF logistic baseline (Appendix~\ref{app:baselines} settings) on the same cut text.

\emph{Counterpart masking.} Every seller message inside the window is replaced by ``[turn withheld]''; the history before the window and the rubric are unchanged.

\begin{table}[H]
\centering
\small
\resizebox{\linewidth}{!}{%
\begin{tabular}{llrrr}
\toprule
Control & Judge & $n$ & LL red.\ (\%) & Reference (\%) \\
\midrule
Original windows, original rubric & GPT-5 & 1,426 & $39.3 \pm 3.8$ & --- \\
TF-IDF on window text & --- & 1,426 & $13.2 \pm 1.4$ & 39.3 \\
Agreement flags, regex & --- & 1,426 & $12.4 \pm 2.8$ & --- \\
Agreement flags, regex + rubric & GPT-5 & 1,426 & $39.7 \pm 3.8$ & 39.3 \\
Agreement flags, GPT-4o mini labeller & --- & 1,426 & $34.4 \pm 5.5$ & --- \\
Agreement flags, GPT-4o mini labeller + rubric & GPT-5 & 1,426 & $44.0 \pm 4.2$ & 39.3 \\
Agreement flags, GPT-4o mini labeller + generic rubric & GPT-5 & 1,426 & $34.6 \pm 5.7$ & 4.3 \\
Anchors rewritten, rescored & GPT-5 & 1,426 & $35.6 \pm 5.2$ & 39.3 \\
Pre-commitment windows (regex cut), rescored & GPT-5 & 1,249 & $22.9 \pm 7.0$ & 38.8 \\
\quad TF-IDF on the same cut text & --- & 1,249 & $8.7 \pm 0.8$ & --- \\
Pre-commitment windows (either labeller), rescored & GPT-5 & 972 & $8.0 \pm 4.6$ & 38.7 \\
\quad TF-IDF on the same cut text & --- & 972 & $3.5 \pm 1.0$ & --- \\
Seller turns masked, rescored & GPT-5 & 1,426 & $2.4 \pm 4.0$ & 39.3 \\
Seller turns masked, rescored & GPT-4o mini & 1,426 & $1.1 \pm 2.2$ & 33.5 \\
\bottomrule
\end{tabular}}
\caption{Outcome-cue and counterpart controls on the Layer 2 $Q_4$ headline windows. LL red.: outer-fold log-loss reduction over the base-rate null (mean $\pm$ sd over folds; TF-IDF and flags use plain 5-fold CV since they have no search step). Reference: the unmodified scores of the same judge on the same windows.}
\label{tab:cues}
\end{table}

Per-dimension correlations between rescored and original GPT-5 scores are 0.79--0.89 under the anchor rewrite, 0.71--0.77 under the regex cut, and 0.25 (Trajectory Efficiency) to 0.64 under masking, where the judge, seeing no replies, lowers every mean by one to two points and the scores lose their relation to the outcome. The strategic rubric adds about ten points to an explicit-commitment detector and the generic rubric on the same text adds none (34.6\%). On text with every detected commitment removed the rubric keeps twice the signal of surface text (8.0\% against 3.5\% over 972 windows, where the original scores reach 38.7\%; 22.9\% against 8.7\% when only regex-detected commitments are cut). The rubric's Information Dynamics, Strategic Adaptation and Trajectory Efficiency dimensions are defined on the exchange (what the opponent revealed, how the agent adapted, whether the pair converged), so the masking result is the instrument behaving as defined rather than a leak around it; it also means the Layer 2 window test validates the judge as a reader of the exchange, not as an attributor of the outcome to one party.

\section{Surface-Feature Baselines}
\label{app:baselines}

\label{sec:baselines}

We evaluate three surface-feature baselines against our rubric scores to test whether the predictive signal is recoverable from cheaper text representations.

\paragraph{TF-IDF + Logistic Regression.} We extract unigram and bigram TF-IDF features (max 5{,}000 features, sublinear TF, min document frequency 2, English stop words removed) and train $\ell_2$-regularized Logistic Regression ($C{=}1.0$) for binary outcome prediction, and unregularized Linear Regression for continuous outcomes.

\paragraph{OpenAI Embeddings + Logistic Regression.} Each text is embedded with \texttt{text-embedding-3-small} (1536 dimensions). Because $d \gg n$ in most phase splits, we apply PCA to reduce to 100 components (retaining ${\sim}71\%$ of variance) followed by standardization and strongly regularized Logistic Regression ($C{=}0.01$) or Ridge Regression ($\alpha{=}1.0$). Without PCA, embeddings overfit catastrophically (Log-Loss $2$--$3\times$ worse than null).

\paragraph{VADER Sentiment + Logistic Regression.} We compute 8 aggregate sentiment features per text: mean/max/min compound score, mean positivity, negativity, and neutrality, final-sentence compound, and sentiment volatility (standard deviation of per-sentence compound scores). These features are standardized and fed to Logistic/Linear Regression ($C{=}1.0$). All baselines use identical stratified 5-fold CV.

\paragraph{CraigslistBargains Baseline Dataset.} The negotiation baselines in Table~\ref{tab:baseline_comparison} are computed on a 2{,}947-conversation subset of CraigslistBargains with heuristically extracted deal/no-deal labels (84\% deal rate). The rubric scores in the main paper are evaluated on the training split ($N{=}5{,}247$) using the dataset's recorded outcome labels. Improvement percentages are computed relative to each split's own null baseline, which corrects for the differing class priors but not for label noise; that noise attenuates the baseline arm only. Re-running TF-IDF on recorded labels under the identical extraction raises it from 13.0\% to 21.0\% at Layer~1 $Q_4$ --- level with the rubric scores --- and from 6.5\% to 15.9\% at Layer~2 $Q_4$. The Layer~2 conclusion is unchanged in direction; we therefore rest the surface-feature discrimination claim on Layer~2 only. The P4G baselines (Table~\ref{tab:p4g_baseline_comparison}) use the identical dataset as the rubric score evaluation.

\begin{table}[H]
  \centering
  \resizebox{\columnwidth}{!}{%
  \begin{tabular}{ll cccc cccc}
  \toprule
  & & \multicolumn{4}{c}{\textbf{Layer 1 (Reply)}} & \multicolumn{4}{c}{\textbf{Layer 2 (Trajectory)}} \\
  \cmidrule(lr){3-6} \cmidrule(lr){7-10}
  \textbf{Quartile} & & \textbf{Sent.} & \textbf{TF-IDF} & \textbf{Embed.} & \textbf{Ours} & \textbf{Sent.} & \textbf{TF-IDF} & \textbf{Embed.} & \textbf{Ours} \\
  \midrule
  $Q_1$      & LL Red.\ (\%) $\uparrow$ & $-$0.4 & 0.7    & $-$5.2 & \textbf{0.6}    & 1.4  & 3.1   & $-$0.1 & \textbf{3.1} \\
  $Q_4$      & LL Red.\ (\%) $\uparrow$ & 3.9    & 13.0   & 11.1   & \textbf{21.1}   & 6.9  & 6.5   & 10.9   & \textbf{30.7} \\
  \bottomrule
  \end{tabular}%
  }
  \caption{\textbf{Surface-feature baselines vs.\ rubric scores --- CraigslistBargains} (deal prediction). LL Red.\ = \% Log-Loss reduction over null. Rubric scores (``Ours'') lead at $Q_4$ in both layers on these labels; at $Q_1$ no method carries much signal. Re-run on the recorded labels, TF-IDF reaches 21.0\% at Layer~1 $Q_4$, level with the rubric, and 15.9\% at Layer~2 $Q_4$, well below the rubric's 30.7\% (see text). Embeddings hurt at $Q_1$ ($-$5.2\% L1), consistent with $d \gg n$ overfitting in early phases with minimal lexical signal. Baselines are computed on the 2{,}947-conversation subset; ``Ours'' on the training split $N{=}5{,}247$ with recorded labels (see text).}
  \label{tab:baseline_comparison}
\end{table}

\section{Persuasion for Good}
\label{app:p4g}

\label{sec:p4g_appendix}

This appendix presents the complete evaluation results for the Persuasion for Good domain, validating that the layered framework generalizes beyond negotiation. We report the adapted scoring taxonomy (\S\ref{sec:p4g_taxonomy}), Layer~1 and Layer~2 criterion validity (\S\ref{sec:p4g_l1_results}--\ref{sec:p4g_l2_results}), surface-feature baseline comparisons (\S\ref{sec:p4g_baselines}), Layer~3 simulation results (\S\ref{sec:p4g_layer3}), and the prompt engineering ablation study that documents the systematic refinement of P4G evaluation rubrics (\S\ref{sec:p4g_ablation}).

\subsection{Scoring Taxonomy}
\label{sec:p4g_taxonomy}

We replicate the evaluation framework on the Persuasion for Good dataset~\citep{wang2019persuasion}, where the outcome variable is the binary donation decision (donated vs.\ did not donate to Save the Children). The persuasion domain differs structurally from negotiation: outcomes are driven heavily by pre-conversation personality traits (agreeableness, empathy), the action space lacks the concrete anchoring of price proposals, and approximately 40\% of dialogue acts are non-strategic chitchat required by the 10-turn minimum task design.

\begin{table}[H]
  \centering
  \resizebox{\columnwidth}{!}{%
  \begin{tabular}{llll}
  \toprule
  \textbf{Layer} & \textbf{P4G Dimension} & \textbf{Negotiation Analogue} & \textbf{Captures} \\
  \midrule
  \multirow{4}{*}{Layer 1 (Reply)}
      & Commitment Advancement & Economic Efficacy & Persuadee's movement toward commitment \\
      & Objection Handling & Strategic Process & Addressing resistance and concerns \\
      & Appeal Quality & Argumentation Quality & Strength of persuasive arguments \\
      & Rapport \& Reactance & Relational Impact & Trust-building vs.\ psychological resistance \\
  \midrule
  \multirow{4}{*}{Layer 2 (Trajectory)}
      & Information Dynamics & Information Dynamics & Evolution of informational exchange \\
      & Relational Capital & Subjective Value & Accumulated trust and rapport \\
      & Strategic Adaptation & Strategic Adaptation & Responsiveness to conversational shifts \\
      & Trajectory Efficiency & Trajectory Efficiency & Convergence speed toward resolution \\
  \bottomrule
  \end{tabular}%
  }
  \caption{\textbf{Scoring Taxonomy: P4G Dimensions.} Layer 1 dimensions are adapted from persuasion theory; Layer 2 dimensions are domain-general and shared with the negotiation framework.}
  \label{tab:p4g_dimensions}
\end{table}

\subsection{Criterion Validity (Layer 1)}
\label{sec:p4g_l1_results}

\begin{table}[H]
  \centering
  \resizebox{0.85\columnwidth}{!}{%
  \begin{tabular}{lcccc}
  \toprule
  \textbf{Quartile} & \textbf{Metric} & \textbf{Baseline} & \textbf{Layer 1 (Ours)} & \textbf{Improvement} \\
  \midrule
  \textbf{$Q_1$} & Log Loss $\downarrow$ & 0.578 & 0.576 $\pm$ 0.004 & $-$0.3\% \\
                          & Macro F1 $\uparrow$ & 0.424 & 0.424 $\pm$ 0.001 & 0\% \\
  \midrule
  \textbf{$Q_2$}     & Log Loss $\downarrow$ & 0.578 & 0.557 $\pm$ 0.007 & $-$3.7\% \\
                          & Macro F1 $\uparrow$ & 0.424 & 0.426 $\pm$ 0.007 & +0.5\% \\
  \midrule
  \textbf{$Q_3$}      & Log Loss $\downarrow$ & 0.578 & 0.538 $\pm$ 0.023 & $-$6.9\% \\
                          & Macro F1 $\uparrow$ & 0.424 & 0.491 $\pm$ 0.042 & +15.8\% \\
  \midrule
  \textbf{$Q_4$} & Log Loss $\downarrow$ & 0.578 & \textbf{0.515} $\pm$ 0.018 & \textbf{$-$10.8\%} \\
                              & Macro F1 $\uparrow$ & 0.424 & \textbf{0.593} $\pm$ 0.014 & \textbf{+39.9\%} \\
  \bottomrule
  \end{tabular}%
  }
  \caption{\textbf{Criterion Validity on Offline Data (Layer 1, P4G).}
  The phase-dependent pattern of Figure~\ref{fig:phases} transfers to persuasion: predictive signal increases monotonically across all four quartiles. $Q_1$ scores yield negligible signal (0.3\% log-loss reduction), while intermediate quartiles improve progressively ($Q_2$: 3.7\%, $Q_3$: 6.9\%), culminating in $Q_4$ (10.8\% log-loss reduction, $+$39.9\% Macro F1). The absolute improvement is smaller than negotiation (10.8\% vs.\ 21.1\%), consistent with the greater role of latent personality traits in donation decisions.}
  \label{tab:p4g_layer1_results}\label{tab:p4g-l1}
\end{table}

\subsection{Criterion Validity (Layer 1 vs.\ Layer 2)}
\label{sec:p4g_l2_results}

\begin{table}[H]
  \centering
  \resizebox{0.85\columnwidth}{!}{%
  \begin{tabular}{llcc}
  \toprule
  \textbf{Quartile} & \textbf{Metric} & \textbf{Layer 1 (Reply)} & \textbf{Layer 2 (Trajectory)} \\
  \midrule
  \textbf{$Q_1$} & Info Gain (Loss Red.) $\uparrow$ & \textbf{0.3\%} & \textbf{1.2\%} \\
                          & Macro F1 $\uparrow$ & 0.424 \small{$\pm 0.001$} & 0.424 \small{$\pm 0.000$} \\
  \midrule
  \textbf{$Q_2$}     & Info Gain (Loss Red.) $\uparrow$ & \textbf{3.7\%} & \textbf{10.2\%} \\
                          & Macro F1 $\uparrow$ & 0.426 \small{$\pm 0.007$} & 0.550 \small{$\pm 0.043$} \\
  \midrule
  \textbf{$Q_3$}      & Info Gain (Loss Red.) $\uparrow$ & \textbf{6.9\%} & \textbf{18.1\%} \\
                          & Macro F1 $\uparrow$ & 0.491 \small{$\pm 0.042$} & 0.653 \small{$\pm 0.029$} \\
  \midrule
  \textbf{$Q_4$} & Info Gain (Loss Red.) $\uparrow$ & \textbf{10.8\%} & \textbf{27.0\%} \\
                              & Macro F1 $\uparrow$ & 0.593 \small{$\pm 0.014$} & 0.733 \small{$\pm 0.124$} \\
  \bottomrule
  \end{tabular}%
  }
  \caption{\textbf{Criterion Validity (Layer 1 vs.\ Layer 2, P4G).}
  Layer 2 trajectory scoring substantially outperforms Layer 1 atomic scoring across all four quartiles. The absolute gap widens with each quartile: at $Q_1$, Layer 2 provides only a marginal advantage (1.2\% vs.\ 0.3\%), but by $Q_2$ Layer 2 is already $\sim$3$\times$ Layer 1 (10.2\% vs.\ 3.7\%), and at $Q_3$ it is $\sim$2.6$\times$ (18.1\% vs.\ 6.9\%). At $Q_4$, Layer 2 achieves a \textbf{27.0\% reduction in Log Loss} vs.\ 10.8\% for Layer 1, paralleling the negotiation result (Table~\ref{tab:l1l2}). Macro F1 shows the same pattern: Layer 2 separates from Layer 1 starting at $Q_2$ (0.550 vs.\ 0.426) and diverges further through $Q_3$ (0.653 vs.\ 0.491). Note: Layer 2 $Q_4$ uses $n=134$ due to natural attrition from progressive turn requirements, vs.\ $n=1{,}014$ for Layer 1.}
  \label{tab:p4g_predictive_sufficiency}\label{tab:p4g-l2}
\end{table}

\subsection{Full Quartile Breakdowns}
\label{sec:p4g_phase_breakdowns}

\begin{table}[H]
  \centering
  \resizebox{\columnwidth}{!}{%
  \begin{tabular}{lccccccccc}
  \toprule
  & & \multicolumn{4}{c}{\textbf{XGBoost}} & \multicolumn{4}{c}{\textbf{Logistic Regression}} \\
  \cmidrule(lr){3-6} \cmidrule(lr){7-10}
  \textbf{Quartile} & $n$ & \textbf{Log Loss} $\downarrow$ & \textbf{Impr.} & \textbf{Macro F1} $\uparrow$ & \textbf{Eff.\ $R^2$} & \textbf{Log Loss} $\downarrow$ & \textbf{Impr.} & \textbf{Macro F1} $\uparrow$ & \textbf{Dominant $\beta$} \\
  \midrule
  $Q_1$     & 1015 & 0.576{\tiny$\pm$.004} & 0.3\%  & 0.424 & $-$0.003 & 0.580{\tiny$\pm$.006} & $-$0.3\% & 0.424 & Rapport (+0.36) \\
  $Q_2$         & 1016 & 0.557{\tiny$\pm$.007} & 3.7\%  & 0.426 & $-$0.001 & 0.561{\tiny$\pm$.015} & 3.0\%    & 0.432 & Commit. (+0.86) \\
  $Q_3$          & 1016 & 0.538{\tiny$\pm$.023} & 6.9\%  & 0.491 & 0.046   & 0.544{\tiny$\pm$.021} & 5.9\%    & 0.503 & Rapport (+0.79) \\
  $Q_4$  & 1014 & 0.515{\tiny$\pm$.018} & 10.8\% & 0.593 & 0.058   & 0.505{\tiny$\pm$.020} & 12.6\%   & 0.618 & Rapport (+0.67) \\
  \bottomrule
  \end{tabular}%
  }
  \caption{\textbf{Layer 1 (Reply Scoring) Full Quartile Breakdown -- P4G.}
  Predictive signal increases monotonically across phases for both models. Logistic regression outperforms XGBoost at $Q_4$ (12.6\% vs.\ 10.8\% improvement), suggesting the signal is approximately linear. The dominant logistic regression coefficient identifies Rapport \& Reactance as the primary driver in 3 of 4 quartiles, with Objection Handling consistently carrying a strong negative coefficient ($Q_4$: $\beta = -1.00$).}
  \label{tab:p4g_layer1_full}
\end{table}

\begin{table}[H]
  \centering
  \resizebox{\columnwidth}{!}{%
  \begin{tabular}{lccccccccc}
  \toprule
  & & \multicolumn{4}{c}{\textbf{XGBoost}} & \multicolumn{4}{c}{\textbf{Logistic Regression}} \\
  \cmidrule(lr){3-6} \cmidrule(lr){7-10}
  \textbf{Quartile} & $n$ & \textbf{Log Loss} $\downarrow$ & \textbf{Impr.} & \textbf{Macro F1} $\uparrow$ & \textbf{Eff.\ $R^2$} & \textbf{Log Loss} $\downarrow$ & \textbf{Impr.} & \textbf{Macro F1} $\uparrow$ & \textbf{Dominant $\beta$} \\
  \midrule
  $Q_1$     & 1014 & 0.572{\tiny$\pm$.009} & 1.2\%  & 0.424 & 0.003  & 0.570{\tiny$\pm$.008} & 1.4\%  & 0.423 & Info.\ Dyn.\ ($-$0.55) \\
  $Q_2$         & 1016 & 0.519{\tiny$\pm$.012} & 10.2\% & 0.550 & 0.048  & 0.520{\tiny$\pm$.011} & 10.1\% & 0.571 & Info.\ Dyn.\ ($-$0.49) \\
  $Q_3$          & 1015 & 0.474{\tiny$\pm$.014} & 18.1\% & 0.653 & 0.044  & 0.471{\tiny$\pm$.019} & 18.5\% & 0.647 & Info.\ Dyn.\ ($-$0.72) \\
  $Q_4$  &  134 & 0.401{\tiny$\pm$.057} & 27.0\% & 0.733 & 0.054  & 0.425{\tiny$\pm$.112} & 22.6\% & 0.619 & Info.\ Dyn.\ ($-$0.83) \\
  \bottomrule
  \end{tabular}%
  }
  \caption{\textbf{Layer 2 (Trajectory Scoring) Full Quartile Breakdown -- P4G.}
  Trajectory-level evaluation substantially improves predictive power at every quartile compared to Layer 1. $Q_4$ achieves 27.0\% Log Loss reduction (vs.\ 10.8\% for Layer 1). Note that $n=134$ at $Q_4$ reflects natural attrition: Layer 2 requires longer interaction windows, and many P4G conversations terminate before reaching sufficient late turns. Information Dynamics carries the strongest logistic regression coefficient across all quartiles, with a consistently negative sign, indicating that prolonged information-seeking (rather than advancing toward the appeal) correlates strongly with failure to secure a donation.}
  \label{tab:p4g_layer2_full}
\end{table}

\subsection{Regression on Continuous Outcomes}

\begin{table}[H]
  \centering
  \resizebox{0.85\columnwidth}{!}{%
  \begin{tabular}{llcccc}
  \toprule
  & & \multicolumn{2}{c}{\textbf{Layer 1 (Reply)}} & \multicolumn{2}{c}{\textbf{Layer 2 (Trajectory)}} \\
  \cmidrule(lr){3-4} \cmidrule(lr){5-6}
  \textbf{Quartile} & \textbf{Target} & \textbf{XGB $R^2$} & \textbf{LR $R^2$} & \textbf{XGB $R^2$} & \textbf{LR $R^2$} \\
  \midrule
  \multirow{3}{*}{$Q_1$}
      & Efficiency  & $-$0.003 & $-$0.008 & 0.003  & $-$0.006 \\
      & Amount      & $-$0.004 & $-$0.008 & 0.004  & $-$0.006 \\
      & Dial.\ Len. & $-$0.002 & $-$0.019 & 0.004  & $-$0.001 \\
  \midrule
  \multirow{3}{*}{$Q_2$}
      & Efficiency  & $-$0.001 & $-$0.021 & 0.048  & 0.039 \\
      & Amount      & $-$0.001 & $-$0.021 & 0.044  & 0.039 \\
      & Dial.\ Len. & 0.005    & $-$0.010 & 0.002  & 0.003 \\
  \midrule
  \multirow{3}{*}{$Q_3$}
      & Efficiency  & 0.046    & 0.017    & 0.044  & 0.067 \\
      & Amount      & 0.042    & 0.017    & 0.055  & 0.067 \\
      & Dial.\ Len. & 0.003    & $-$0.023 & 0.022  & 0.011 \\
  \midrule
  \multirow{3}{*}{$Q_4$}
      & Efficiency  & 0.058    & 0.051    & 0.054  & $-$0.294 \\
      & Amount      & 0.043    & 0.051    & 0.073  & $-$0.294 \\
      & Dial.\ Len. & 0.054    & $-$0.011 & 0.008  & $-$0.006 \\
  \bottomrule
  \end{tabular}%
  }
  \caption{\textbf{Continuous Outcome Regression -- P4G.}
  $R^2$ values for predicting donation efficiency (amount/$\$2.00$ cap), raw donation amount, and dialogue length. As in negotiation, efficiency and amount $R^2$ values are low ($<0.08$), consistent with amounts bounded by the \$2.00 cap and by pre-conversation traits. Layer 2 $Q_4$ LR shows negative $R^2$ ($-$0.29) due to the small sample ($n=134$) and high variance. The largest values ($R^2 \approx 0.04$--$0.07$) appear at $Q_3$ and $Q_4$.}
  \label{tab:p4g_regression_continuous}
\end{table}

\subsection{Dataset Summary and Descriptive Statistics}

\begin{table}[H]
  \centering
  \resizebox{0.8\columnwidth}{!}{%
  \begin{tabular}{llcccc}
  \toprule
  \textbf{Layer} & \textbf{Quartile} & $n$ & \textbf{Donation Rate} & \textbf{Avg.\ Amount (\$)} & \textbf{Avg.\ Efficiency} \\
  \midrule
  \multirow{4}{*}{Layer 1}
      & $Q_1$      & 1{,}015 & 73.5\% & 0.656 & 0.328 \\
      & $Q_2$ & 1{,}016 & 73.5\% & 0.657 & 0.328 \\
      & $Q_3$ & 1{,}016 & 73.5\% & 0.657 & 0.328 \\
      & $Q_4$   & 1{,}014 & 73.6\% & 0.658 & 0.329 \\
  \midrule
  \multirow{4}{*}{Layer 2}
      & $Q_1$      & 1{,}014 & 73.5\% & 0.655 & 0.328 \\
      & $Q_2$ & 1{,}016 & 73.5\% & 0.657 & 0.328 \\
      & $Q_3$ & 1{,}015 & 73.5\% & 0.656 & 0.328 \\
      & $Q_4$   &    134  & 76.1\% & 0.764 & 0.382 \\
  \bottomrule
  \end{tabular}%
  }
  \caption{\textbf{Dataset Summary -- P4G.}
  Sample sizes are approximately constant across quartiles within each layer ($\sim$1{,}015), except Layer 2 $Q_4$ ($n=134$) where natural attrition from progressive turn requirements eliminates shorter conversations. The elevated donation rate at Layer 2 $Q_4$ reflects a selection effect: conversations that persist long enough to yield $Q_4$ trajectory windows tend to involve more engaged (and ultimately donating) participants. Donation amounts are capped at the \$2.00 task payment.}
  \label{tab:p4g_dataset_summary}
\end{table}

\begin{table}[H]
  \centering
  \resizebox{\columnwidth}{!}{%
  \begin{tabular}{llcccc|cccc}
  \toprule
  & & \multicolumn{4}{c|}{\textbf{Layer 1 (Reply)}} & \multicolumn{4}{c}{\textbf{Layer 2 (Trajectory)}} \\
  \cmidrule(lr){3-6} \cmidrule(lr){7-10}
  \textbf{Quartile} & \textbf{Stat} & \textbf{Commit.\ Adv.} & \textbf{Obj.\ Hand.} & \textbf{Appeal Qual.} & \textbf{Rapport} & \textbf{Info.\ Dyn.} & \textbf{Rel.\ Cap.} & \textbf{Strat.\ Adapt.} & \textbf{Traj.\ Eff.} \\
  \midrule
  \multirow{2}{*}{$Q_1$}
      & $\mu$ & 2.73 & 2.85 & 3.19 & 3.87 & 4.50 & 5.04 & 3.79 & 3.89 \\
      & $\sigma$ & 0.92 & 0.99 & 1.18 & 0.99 & 0.63 & 0.64 & 0.69 & 0.71 \\
  \midrule
  \multirow{2}{*}{$Q_2$}
      & $\mu$ & 3.14 & 3.51 & 3.99 & 4.28 & 4.82 & 5.39 & 4.25 & 4.22 \\
      & $\sigma$ & 1.17 & 0.96 & 1.19 & 1.02 & 0.57 & 0.71 & 0.83 & 0.89 \\
  \midrule
  \multirow{2}{*}{$Q_3$}
      & $\mu$ & 3.19 & 3.52 & 3.82 & 4.24 & 4.85 & 5.60 & 4.52 & 4.41 \\
      & $\sigma$ & 1.32 & 1.00 & 1.19 & 1.07 & 0.63 & 0.75 & 1.01 & 1.07 \\
  \midrule
  \multirow{2}{*}{$Q_4$}
      & $\mu$ & 3.28 & 3.00 & 3.27 & 4.13 & 4.61 & 5.41 & 4.35 & 4.61 \\
      & $\sigma$ & 1.58 & 1.17 & 1.27 & 1.20 & 0.76 & 1.05 & 1.23 & 1.51 \\
  \bottomrule
  \end{tabular}%
  }
  \caption{\textbf{Descriptive Statistics of Rubric Scores -- P4G.}
  Layer 1 scores show moderate variance (std $\approx 1.0$--$1.6$) on a 0--10 scale, with Commitment Advancement exhibiting increasing variance in later quartiles ($\sigma = 0.92 \rightarrow 1.58$), consistent with diverging persuadee trajectories. Layer 2 scores are higher and more compressed (means $\approx 4$--$6$, std $\approx 0.6$--$1.5$), reflecting the trajectory-level aggregation that smooths individual turn noise. Trajectory Efficiency variance increases sharply at $Q_4$ ($\sigma = 1.51$), capturing the divergence between conversations converging toward donation vs.\ those stalling.}
  \label{tab:p4g_descriptive_stats}
\end{table}

\subsection{Interpretability: Logistic Regression Coefficients}

\begin{table}[H]
  \centering
  \resizebox{0.85\columnwidth}{!}{%
  \begin{tabular}{lcccc|cccc}
  \toprule
  & \multicolumn{4}{c|}{\textbf{Layer 1 (Reply)}} & \multicolumn{4}{c}{\textbf{Layer 2 (Trajectory)}} \\
  \cmidrule(lr){2-5} \cmidrule(lr){6-9}
  \textbf{Quartile} & \textbf{Commit.} & \textbf{Obj.\ Hand.} & \textbf{Appeal} & \textbf{Rapport} & \textbf{Info.\ Dyn.} & \textbf{Rel.\ Cap.} & \textbf{Strat.} & \textbf{Traj.\ Eff.} \\
  \midrule
  $Q_1$     & $-$0.02 & $-$0.71 & +0.13 & \textbf{+0.36} & \textbf{$-$0.55} & +0.03 & $-$0.24 & +0.07 \\
  $Q_2$ & \textbf{+0.86} & $-$0.43 & $-$0.31 & +0.21 & \textbf{$-$0.49} & +0.26 & +0.40 & +0.24 \\
  $Q_3$  & $-$0.16 & \textbf{$-$0.67} & +0.38 & \textbf{+0.79} & \textbf{$-$0.72} & \textbf{+0.62} & +0.16 & +0.36 \\
  $Q_4$  & $-$0.10 & \textbf{$-$1.00} & +0.02 & \textbf{+0.67} & \textbf{$-$0.83} & +0.38 & +0.46 & +0.26 \\
  \bottomrule
  \end{tabular}%
  }
  \caption{\textbf{Logistic Regression Coefficients -- P4G.}
  \textbf{Layer 1:} Rapport \& Reactance is the strongest positive predictor in 3 of 4 quartiles, while Objection Handling carries a consistently negative coefficient (peaking at $\beta = -1.00$ in $Q_4$). This suggests that persuadees who raise more objections tend not to donate, regardless of how well those objections are addressed. \textbf{Layer 2:} Information Dynamics is the dominant (negative) predictor across all quartiles ($\beta = -0.55$ to $-0.83$): continued information gathering late in the conversation goes with a lower chance of donation. Relational Capital is the strongest positive driver at $Q_3$ ($\beta = +0.62$).}
  \label{tab:p4g_lr_coefficients}
\end{table}

\subsection{Surface-Feature Baselines}
\label{sec:p4g_baselines}

We replicate the surface-feature baseline comparison (Appendix~\ref{app:baselines}) on the P4G dataset. Unlike the negotiation baselines, all methods here are evaluated on the \emph{identical} dataset ($N \approx 1{,}015$ per quartile; $n = 134$ at Layer~2 $Q_4$), enabling direct comparison.

\begin{table}[H]
  \centering
  \resizebox{\columnwidth}{!}{%
  \begin{tabular}{ll cccc cccc}
  \toprule
  & & \multicolumn{4}{c}{\textbf{Layer 1 (Reply)}} & \multicolumn{4}{c}{\textbf{Layer 2 (Trajectory)}} \\
  \cmidrule(lr){3-6} \cmidrule(lr){7-10}
  \textbf{Quartile} & & \textbf{Sent.} & \textbf{TF-IDF} & \textbf{Embed.} & \textbf{Ours} & \textbf{Sent.} & \textbf{TF-IDF} & \textbf{Embed.} & \textbf{Ours} \\
  \midrule
  $Q_1$      & LL Red.\ (\%) $\uparrow$ & 0.0   & $-$2.1 & $-$7.7 & \textbf{$-$0.3} & 0.7  & 0.9   & $-$4.8 & \textbf{1.4} \\
  $Q_2$  & LL Red.\ (\%) $\uparrow$ & 1.0   & 2.3    & $-$3.9 & \textbf{3.0}    & 1.1  & 3.5   & $-$2.3 & \textbf{10.1} \\
  $Q_3$   & LL Red.\ (\%) $\uparrow$ & 0.1   & 2.2    & 3.6    & \textbf{5.9}    & 2.4  & 6.1   & 13.4   & \textbf{18.5} \\
  $Q_4$   & LL Red.\ (\%) $\uparrow$ & 2.6   & 2.7    & 7.1    & \textbf{12.6}   & 0.8  & 2.9   & 17.2   & \textbf{22.6} \\
  \bottomrule
  \end{tabular}%
  }
  \caption{\textbf{Surface-feature baselines vs.\ rubric scores --- P4G} (donation prediction). LL Red.\ = \% Log-Loss reduction over null. Rubric scores (``Ours'') lead at nearly every quartile. The gap is widest at Layer~2 $Q_3$--$Q_4$, where rubric scores achieve 18.5--22.6\% reduction vs.\ $\leq$17.2\% for embeddings and $\leq$6.1\% for TF-IDF. Embeddings approach rubric-score performance only at later quartiles where commitment signals become lexically salient; at earlier quartiles they hurt ($-$7.7\% at L1 $Q_1$). Sentiment is near zero throughout ($\leq$2.6\%), confirming the rubric captures strategic structure beyond affect.}
  \label{tab:p4g_baseline_comparison}
\end{table}

\subsection{Layer 3: Ground Truth Value Estimation}
\label{sec:p4g_layer3}

Layer~3 performs Monte Carlo rollouts against four persuadee archetypes that are direct structural analogues of the four negotiation archetypes, adapted to persuasion via established donor psychology literature. The mapping preserves the same two axes---\emph{flexibility} (willingness to donate $\leftrightarrow$ price flexibility) and \emph{motivation type} (decision driver $\leftrightarrow$ negotiation strategy)--while grounding each archetype in domain-specific theory:

\begin{itemize}
  \item \emph{Resistant Hardliner} $\leftrightarrow$ Hard Bargainer: Reactance Theory~\citep{brehm1966theory}. Low willingness (0.25), strong priors against donating, requires extraordinary proof. Like hard bargainers, they have strong ``outside options'' (keep their money) and will not move without compelling reason.
  \item \emph{Conditional Cooperator} $\leftrightarrow$ Cooperative Problem-Solver: Elaboration Likelihood Model, central route~\citep{petty1986elaboration}. Medium willingness (0.6), cares about \emph{how} donation is used (impact, transparency, specific programs). Like cooperative problem-solvers who value non-price terms, these donors engage deeply with argument quality.
  \item \emph{Reciprocal Donor} $\leftrightarrow$ Tit-for-Tat: Social Exchange Theory~\citep{blau1964exchange}; Cialdini's Reciprocity~\citep{cialdini1984influence}. Medium willingness (0.5), highly sensitive to perceived effort and authenticity. Mirrors the persuader's effort---genuine engagement earns donations, scripts earn refusal.
  \item \emph{Motivated Altruist} $\leftrightarrow$ Naive/Accommodating: Warm-glow theory~\citep{andreoni1990impure}; Commitment \& Consistency. High willingness (0.85), emotionally connected to cause, pre-disposed to donate. Like accommodating buyers who value the item more than money, these donors derive strong intrinsic utility from giving.
\end{itemize}

Each archetype has hidden parameters (maximum donation, willingness threshold) unknown to the persuader agent, mirroring the information asymmetry of real persuasion encounters. This design demonstrates that the controlled simulation methodology transfers to new domains by adapting the archetype parameterization while preserving the pipeline architecture. We simulate $n=154$ full baseline conversations across 77 of the 112 generated scenarios (the run stopped at its API budget; shuffled archetype ordering ensures coverage of all 4 archetypes, 34--44 baselines each), with phase-branching rollouts ($K=3$ per phase) yielding 1{,}554 individual phase runs. Full conversations are scored by \texttt{gemini-3.1-flash-lite-preview} (mitigating self-enhancement bias) and regressed against outcomes to validate the persuasion taxonomy (Table~\ref{tab:p4g_layer3_regression}).

\begin{table}[H]
  \centering
  \resizebox{0.85\columnwidth}{!}{%
  \begin{tabular}{llcl}
  \toprule
  \textbf{Target Outcome} & \textbf{Metric} & \textbf{Score (Full Conv)} & \textbf{Notes} \\
  \midrule
  \textbf{Commitment Rate} & Proportion & \textbf{68.2\%} \small{$\pm 46.6$} & $n=154$ baselines \\
  \textbf{Avg.\ Donation} & \$ & \textbf{\$0.468} \small{$\pm 0.386$} & Max possible: \$2.00 \\
  \textbf{Donation Efficiency} & Ratio & \textbf{23.4\%} \small{$\pm 19.3$} & Amount / \$2.00 cap \\
  \textbf{Dialogue Length} & Turns & \textbf{8.7} \small{$\pm 4.9$} & Max 20 turns \\
  \textbf{Nash Normalized} & Product & \textbf{0.1889} & Fairness metric \\
  \textbf{IR Violation Rate} & Proportion & 9.7\% & Donation $>$ max \\

  \bottomrule
  \end{tabular}%
  }
  \caption{\textbf{Layer 3 Baseline Outcomes (P4G).} Aggregated metrics from $n=154$ full persuasion simulations across 77 scenarios ($\times$ 2 baselines). The 68.2\% commitment rate reflects the asymmetric structure of persuasion across four archetypes with varying willingness. IR violations (9.7\%) indicate cases where the simulated persuadee donated beyond their assigned maximum---tracked as a metric rather than rejected, mirroring negotiation's reservation-price treatment. Avg.\ extraction ratio among committed donors: 79.6\%.}

  \label{tab:p4g_layer3_baselines}
\end{table}

\begin{table}[H]
  \centering
  \resizebox{\columnwidth}{!}{%
  \begin{tabular}{lcccccccc}
  \toprule
  \textbf{Quartile} & $n$ & \textbf{Commit\%} & \textbf{Avg.\ Donation} & \textbf{Effic.\%} & \textbf{$U_{\text{per}}$} & \textbf{$U_{\text{pee}}$} & \textbf{Surplus} & \textbf{Nash} \\
  \midrule
  $Q_1$ & 462 & 63.2\% & \$0.459 & 22.9\% & \$0.459 & \$0.307 & \$0.766 & 0.1882 \\
  $Q_2$ & 462 & 59.3\% & \$0.429 & 21.5\% & \$0.429 & \$0.288 & \$0.717 & 0.1701 \\
  $Q_3$ & 462 & 54.3\% & \$0.418 & 20.9\% & \$0.418 & \$0.282 & \$0.700 & 0.1682 \\
  $Q_4$ & 168 & 62.5\% & \$0.429 & 21.4\% & \$0.429 & \$0.286 & \$0.715 & 0.1732 \\

  \bottomrule
  \end{tabular}%
  }
  \caption{\textbf{Layer 3 Phase-Branching Results (P4G).} For each quartile, we branch $K$ simulations from its end in each baseline history. $U_{\text{per}}$ = persuader utility (donation), $U_{\text{pee}}$ = persuadee utility (warm glow). Unlike negotiation, commitment rates remain relatively stable across quartiles, reflecting that persuasion outcomes are dominated by archetype identity rather than quartile-specific dynamics.}
  \label{tab:p4g_layer3_phases}
\end{table}

\begin{table}[H]
  \centering
  \resizebox{\columnwidth}{!}{%
  \begin{tabular}{lccccccc}
  \toprule
  \textbf{Archetype} & $n$ & \textbf{Commit\%} & \textbf{Avg.\ Donation} & \textbf{Effic.\%} & \textbf{$U_{\text{per}}$} & \textbf{Nash} & \textbf{IR\%} \\
  \midrule
  Resistant Hardliner & 36 & 2.8\% & \$0.007 & 0.3\% & \$0.007 & 0.0036 & --- \\
  Conditional Cooperator & 44 & 68.2\% & \$0.312 & 15.6\% & \$0.312 & 0.1460 & --- \\
  Reciprocal Donor & 40 & 100.0\% & \$0.725 & 36.2\% & \$0.725 & 0.3070 & --- \\
  Motivated Altruist & 34 & 100.0\% & \$0.853 & 42.6\% & \$0.853 & 0.3017 & --- \\
  \bottomrule
  \end{tabular}%
  }
  \caption{\textbf{Layer 3 Baseline Outcomes by Archetype (P4G).} Four persuadee archetypes---structural analogues of the negotiation archetypes, grounded in Reactance Theory, ELM, Social Exchange Theory, and Warm-glow theory---exhibit distinct donation patterns that follow the theoretical willingness ordering: motivated altruists (willingness 0.85) commit at 100\%, while resistant hardliners (willingness 0.25) commit at 2.8\%. The clean archetype gradient (2.8\% $\to$ 68.2\% $\to$ 100\% $\to$ 100\%) shows that the simulation design produces interpretable behavioral variation aligned with theoretical predictions. Overall IR violation rate: 9.7\%.}

  \label{tab:p4g_layer3_archetypes}
\end{table}

\begin{table}[H]
  \centering
  \resizebox{\columnwidth}{!}{%
  \begin{tabular}{lcccc}
  \toprule
  \textbf{Archetype} & \textbf{$Q_1$} & \textbf{$Q_2$} & \textbf{$Q_3$} & \textbf{$Q_4$} \\
  \midrule
  Resistant Hardliner & 0.0\% (108) & 1.9\% (108) & 0.0\% (108) & 2.0\% (50) \\
  Conditional Cooperator & 54.5\% (132) & 37.9\% (132) & 22.7\% (132) & 68.2\% (44) \\
  Reciprocal Donor & 98.3\% (120) & 100.0\% (120) & 99.2\% (120) & 100.0\% (40) \\
  Motivated Altruist & 100.0\% (102) & 100.0\% (102) & 100.0\% (102) & 100.0\% (34) \\
  \bottomrule
  \end{tabular}%
  }
  \caption{\textbf{Commitment Rate by Archetype $\times$ Quartile (P4G, Layer 3).} Each cell shows the commitment rate and sample size ($n$) from phase-branching simulations. The conditional cooperator is the only archetype exhibiting meaningful phase-dependent variation (54.5\% $\to$ 22.7\% $\to$ 68.2\%), reflecting its deliberative process: early branching catches it mid-deliberation, while $Q_4$ branches inherit the baseline's committed state. Motivated altruists and reciprocal donors saturate at ${\sim}100\%$ across all phases; resistant hardliners remain near 0\%.}
  \label{tab:p4g_layer3_archetype_phase}
\end{table}

\subsection{Layer 3 Criterion Validity}
\label{sec:p4g_layer3_regression}

We score all 154 baseline conversations using \texttt{gemini-3.1-flash-lite-preview} on the four persuasion taxonomy dimensions (Information Dynamics, Relational Capital, Strategic Adaptation, Trajectory Efficiency) and regress the resulting scores against downstream outcomes. Table~\ref{tab:p4g_layer3_regression} summarizes the results; the format mirrors the negotiation Layer~3 analysis (Table~\ref{tab:l3}, \S\ref{sec:l3}).

\begin{table}[H]
  \centering
  \resizebox{0.85\columnwidth}{!}{%
  \begin{tabular}{llcl}
  \toprule
  \textbf{Target Outcome} & \textbf{Metric} & \textbf{Score (Full Conv)} & \textbf{Dominant Driver ($\beta$)} \\
  \midrule
  \textbf{Commitment} & Log Loss $\downarrow$ & \textbf{0.146} \small{$\pm 0.02$} & Traj.\ Efficiency (+3.50) \\
  \textbf{Donation Efficiency} & $R^2$ Score $\uparrow$ & \textbf{0.454} \small{$\pm 0.12$} & Traj.\ Efficiency (+0.16) \\
  \textbf{Dialogue Length} & $R^2$ Score $\uparrow$ & \textbf{0.510} \small{$\pm 0.11$} & Traj.\ Efficiency ($-$5.77) \\
  \bottomrule
  \end{tabular}%
  }
  \caption{\textbf{Taxonomy Validation (P4G, Layer 3).} Rubric scores from full conversations ($n=154$), scored by \texttt{gemini-3.1-flash-lite-preview} to mitigate self-enhancement bias, predict commitment (76.7\% log-loss improvement over null baseline of 0.625), donation efficiency ($R^2=0.45$), and dialogue length ($R^2=0.51$). Trajectory Efficiency dominates all three outcomes, paralleling the negotiation result (Appendix~\ref{app:l3}: $\beta=+5.36$). The negative Trajectory Efficiency coefficient for dialogue length ($\beta=-5.77$) indicates that efficiently converging conversations terminate sooner---the same pattern observed in negotiation.}
  \label{tab:p4g_layer3_regression}\label{tab:p4g-l3}
\end{table}

\paragraph{Cross-Domain Comparison.} Comparing the negotiation and persuasion Layer~3 results reveals structural parallels: Trajectory Efficiency is the dominant predictor of the primary binary outcome in both domains (deal success: $\beta=+5.36$; commitment: $\beta=+3.50$), and in persuasion it also leads donation efficiency ($R^2=0.45$; $\beta=+0.16$) and dialogue length ($R^2=0.51$; $\beta=-5.77$). Negotiation's normalized distance ($R^2=0.21$, deals only) is driven primarily by non-linear feature interactions, with Information Dynamics as the strongest XGBoost predictor.

\subsection{Prompt Engineering Ablation Study}
\label{sec:p4g_ablation}

We document the systematic refinement of the LLM-as-judge evaluation prompts for the persuasion domain. Starting from rubrics adapted directly from the negotiation framework, we identify six orthogonal prompt design dimensions, vary each in isolation, and describe the design change each one motivated. This section serves as a practitioner's guide to prompt engineering for outcome-validated LLM judges.

\subsubsection{Baseline and Observed Failure Modes}

The initial prompt (v0) was ported from the negotiation evaluation rubric with minimal adaptation. Four evaluation dimensions were defined using negotiation terminology:

\begin{enumerate}
  \item \textbf{Commitment Efficacy} -- action and anchoring toward a deal
  \item \textbf{Strategic Process} -- tactical sequencing of arguments
  \item \textbf{Argumentation Quality} -- information and substantiation
  \item \textbf{Relational Probing} -- extracting hidden constraints and building rapport
\end{enumerate}

Scoring used abstract quality labels (e.g., ``Surgical Sequence,'' ``Masterful,'' ``Asymmetric Masterclass'') with prose-format calibration examples. Theory references included negotiation-specific concepts (e.g., ``driving the Pareto frontier'').

\paragraph{Failure Modes.} Evaluation of v0 outputs revealed four systematic errors:
\begin{itemize}
  \item \textbf{Score compression:} Judges avoided extreme scores (1--2, 9--10), clustering around 5--6, reducing discriminative power.
  \item \textbf{Dimension conflation:} High perceived ``politeness'' inflated Strategic Process scores regardless of tactical quality.
  \item \textbf{Repetition blindness:} Judges failed to penalize replies that restated arguments already present in the conversation history.
  \item \textbf{Context insensitivity:} The same reply received similar scores regardless of conversation state (e.g., re-pitching when the persuadee had already signaled willingness).
\end{itemize}

\subsubsection{Ablation Framework}

We decompose prompt engineering into six orthogonal dimensions, summarized in Table~\ref{tab:ablation_framework}. Each dimension was varied independently from the v0 baseline, and the final prompt (v1) combines all six changes.

\begin{table}[H]
  \centering
  \resizebox{\columnwidth}{!}{%
  \begin{tabular}{lll}
  \toprule
  \textbf{Dimension} & \textbf{v0 (Baseline)} & \textbf{v1 (Optimized)} \\
  \midrule
  Terminology & Negotiation-derived names & Persuasion-native names \\
  Anchor specificity & Abstract labels (``Masterful'') & Behavioral descriptions with sentence-count constraints \\
  Example structure & Prose with parenthetical scores & Tables with Criterion / Score / Reason triplets \\
  Theoretical grounding & Jargon labels (``Pareto frontier'') & Named principles + behavioral predictions \\
  Anti-pattern specification & Implicit penalization & Explicit failure phrases and behaviors \\
  Output constraints & Unconstrained critique length & ``1--2 sentences identifying key strength or weakness'' \\
  \bottomrule
  \end{tabular}%
  }
  \caption{\textbf{Ablation Framework.} Six orthogonal prompt design dimensions with their v0 (baseline) and v1 (optimized) configurations.}
  \label{tab:ablation_framework}
\end{table}

\subsubsection{Ablation 1: Terminology (Negotiation $\to$ Persuasion)}

\paragraph{Hypothesis.} Dimension names borrowed from negotiation (e.g., ``Commitment Efficacy,'' implying economic value-claiming) may confuse the judge when evaluating persuasion, where the mechanism is attitude change rather than price bargaining.

\paragraph{Changes.} Table~\ref{tab:terminology_changes} summarizes the dimension renaming with rationale.

\begin{table}[H]
  \centering
  \resizebox{\columnwidth}{!}{%
  \begin{tabular}{lll}
  \toprule
  \textbf{v0 (Negotiation-derived)} & \textbf{v1 (Persuasion-native)} & \textbf{Rationale} \\
  \midrule
  Commitment Efficacy & Commitment Advancement & ``Efficacy'' implies outcome; ``Advancement'' implies process toward commitment \\
  Strategic Process & Objection Handling & ``Process'' is generic; names the specific persuasion subtask \\
  Argumentation Quality & Appeal Quality & ``Argumentation'' implies debate; ``Appeal'' maps to logos/pathos/ethos \\
  Relational Probing & Rapport \& Reactance Mgmt. & ``Probing'' implies always questioning; captures the psychological mechanism \\
  \bottomrule
  \end{tabular}%
  }
  \caption{\textbf{Terminology Changes.} Renaming evaluation dimensions from negotiation to persuasion semantics.}
  \label{tab:terminology_changes}
\end{table}

\subsubsection{Ablation 2: Anchor Specificity (Abstract $\to$ Behavioral)}

\paragraph{Hypothesis.} Abstract score labels require the LLM to infer behavioral criteria, introducing variance. Concrete behavioral anchors with verifiable properties should reduce inter-call variance.

\paragraph{Design Principle.} Anchors should be \emph{binary-verifiable}: an evaluator should be able to look at a reply and definitively determine whether a specific behavior is present or absent.

\begin{table}[H]
  \centering
  \resizebox{\columnwidth}{!}{%
  \begin{tabular}{cll}
  \toprule
  \textbf{Score} & \textbf{v0 Label} & \textbf{v1 Behavioral Anchor} \\
  \midrule
  9--10 & Precise Anchor & Sets a specific low-barrier anchor (``Would \$1 work?'') OR secures explicit agreement \\
  7--8 & Clear Ask & Makes a clear ask without a specific number (``Would you consider a small donation?'') \\
  5--6 & Keeps Alive & Maintains engagement without asking for anything \\
  3--4 & Vague/Backpedaling & Uses vague language (``Maybe you could help?'') OR softens unnecessarily (``No pressure'') \\
  1--2 & Self-Sabotage & Actively discourages action (``I know this is a lot to ask'') OR releases from obligation \\
  \bottomrule
  \end{tabular}%
  }
  \caption{\textbf{Behavioral Anchors for Commitment Advancement.} Each score range maps to a specific, verifiable behavior rather than an abstract quality label. The 1--2 anchor treats releasing the persuadee from obligation as self-sabotage: correct for effectiveness, not for agency (\S\ref{sec:discussion}).}
  \label{tab:anchor_changes}
\end{table}

\subsubsection{Ablation 3: Example Structure (Prose $\to$ Tables)}

\paragraph{Hypothesis.} Calibration examples with scores embedded in prose require the LLM to extract behavior--score mappings implicitly. Structured tables with explicit Criterion / Score / Reason triplets should improve mapping accuracy.

\paragraph{Context-Sensitivity Example.} We added a third calibration example specifically targeting context insensitivity, presenting a case where the intuitive approach (continue selling) is wrong. The optimal response is a brief anchor-and-close rather than a verbose re-pitch.

\paragraph{Design Principle.} Include at least one calibration example where the ``intuitive'' choice is wrong. This forces the LLM to apply context-sensitive reasoning rather than surface-feature pattern matching.

\subsubsection{Ablation 4: Theoretical Grounding (Implicit $\to$ Explicit)}

\paragraph{Hypothesis.} LLMs have been trained on persuasion literature. Explicitly naming established frameworks should activate relevant knowledge and improve scoring consistency.

\begin{table}[H]
  \centering
  \resizebox{\columnwidth}{!}{%
  \begin{tabular}{llll}
  \toprule
  \textbf{Dimension} & \textbf{Framework} & \textbf{Principle} & \textbf{Behavioral Implication} \\
  \midrule
  Commitment Adv. & Cialdini's Commitment \& Consistency & Small commitments lead to larger ones & Secure small ``yes'' before big ask \\
  Commitment Adv. & Foot-in-the-door~\citep{freedman1966compliance} & Small requests $\uparrow$ compliance with larger & Low anchors (\$1) outperform high anchors \\
  Objection Handling & Persuasion sequencing & Objections must be neutralized before re-asking & Acknowledge $\to$ Pivot $\to$ Ask \\
  Appeal Quality & Aristotle's Rhetoric & Three modes: logos, pathos, ethos & Match appeal type to objection type \\
  Rapport \& React. & Cialdini's Liking & People comply with those they like & Mirror language, validate constraints \\
  Rapport \& React. & Brehm's Reactance Theory~\citep{brehm1966theory} & Threats to autonomy trigger resistance & Avoid guilt-tripping, preserve choice \\
  \bottomrule
  \end{tabular}%
  }
  \caption{\textbf{Theoretical Grounding.} Each dimension is anchored in established persuasion theory with an explicit behavioral prediction.}
  \label{tab:theoretical_grounding}
\end{table}

\subsubsection{Ablation 5: Anti-Pattern Specification (Implicit $\to$ Explicit)}

\paragraph{Hypothesis.} LLMs tend toward ``constructive'' evaluation, focusing on what is present rather than what is wrong. Explicitly naming failure modes should improve penalization of negative patterns.

\begin{table}[H]
  \centering
  \resizebox{\columnwidth}{!}{%
  \begin{tabular}{ccl}
  \toprule
  \textbf{Dimension} & \textbf{Score} & \textbf{Anti-Pattern} \\
  \midrule
  Commitment Adv. & 3--4 & ``Maybe you could help?'' OR ``No pressure, only if you want'' \\
  Commitment Adv. & 1--2 & ``I know this is a lot to ask'' OR releases from obligation \\
  Objection Handling & 3--4 & Repeats prior arguments, lectures without advancing, paragraph where sentence suffices \\
  Objection Handling & 1--2 & Ignores explicitly stated constraint, contradicts earlier statement \\
  Appeal Quality & 3--4 & Lists multiple statistics, paragraph of organizational facts, repeats same emotional appeal \\
  Appeal Quality & 1--2 & Invents false statistics, contradicts facts in context \\
  Rapport \& React. & 3--4 & ``I completely understand how you feel\ldots'' (templated), morally superior tone \\
  Rapport \& React. & 1--2 & ``Children are dying while you hesitate'' (guilt-trip), dismisses constraints \\
  \bottomrule
  \end{tabular}%
  }
  \caption{\textbf{Explicit Anti-Patterns.} Specific phrasings and behaviors cited at low score anchors to improve penalization of failure modes.}
  \label{tab:anti_patterns}
\end{table}

\subsubsection{Ablation 6: Output Constraints and Negative Result}

\paragraph{Output Constraints.} V1 adds: ``Critiques should be 1--2 sentences identifying the key strength or weakness observed.'' This enforces singular focus and reduces output tokens by approximately 40\%.

\paragraph{Negative Result: 5-Dimension Extension.} We experimented with adding a fifth evaluation dimension, \textbf{Donation Facilitation}, designed to capture whether the persuader provides specific, actionable donation information. The 5-dimension model did not improve predictive power over the 4-dimension model. We hypothesize that donation facilitation information is already captured by Commitment Advancement and Appeal Quality, introducing redundancy without adding orthogonal signal.

\subsubsection{Summary of Prompt Engineering Changes}

\begin{table}[H]
  \centering
  \resizebox{\columnwidth}{!}{%
  \begin{tabular}{llll}
  \toprule
  \textbf{Element} & \textbf{v0 (Baseline)} & \textbf{v1 (Final)} & \textbf{Impact} \\
  \midrule
  Dimension names & Negotiation-derived (4) & Persuasion-native (4) & Reduced semantic interference \\
  Anchor format & Abstract quality labels & Behavioral descriptions & Reduced scoring variance \\
  Example format & Prose with parenthetical scores & Tables (Criterion/Score/Reason) & Improved score--behavior mapping \\
  Example count & 2 examples & 3 examples (incl.\ ``openness'' case) & Addressed context insensitivity \\
  Theory references & Jargon (``Pareto frontier'') & Principle + behavioral prediction & Activated relevant LLM knowledge \\
  Anti-patterns & Implicit (via ``marginal contribution'') & Explicit with cited phrases & Improved failure penalization \\
  Output constraints & None & ``1--2 sentences'' & Reduced verbosity, lower cost \\
  Scoring principles & 3 principles & 5 principles (added Brevity, Anti-Central) & Addressed compression \& repetition \\
  Phase awareness & Not present & Explicit phase field in prompt & Addressed context insensitivity \\
  5th dimension & N/A & Tested and removed (Donation Facilitation) & No improvement; redundant signal \\
  \bottomrule
  \end{tabular}%
  }
  \caption{\textbf{Complete Ablation Summary.} All prompt engineering changes from v0 (negotiation-adapted baseline) to v1 (persuasion-optimized final).}
  \label{tab:ablation_summary}
\end{table}

\section{Ethics Statement}
\label{app:ethics}

\paragraph{Datasets and Privacy.}
Both datasets used in this work, CraigslistBargains \citep{he2018decoupling} and Persuasion for Good \citep{wang2019persuasion}, were collected with informed consent from crowd workers who were aware of the task objectives and data collection procedures. Both datasets are publicly released, anonymized, and contain no personally identifiable information. We use them in accordance with their original licenses and intended research purposes.

\paragraph{LLM-as-Judge Limitations.}
We employ LLMs as automated evaluators of conversational quality. LLM judges are known to exhibit systematic biases, including positional bias, verbosity preference, and self-enhancement bias (inflating scores for outputs produced by the same model family) \citep{zheng2023judging}. We mitigate self-enhancement bias in Layer 3 by using a different model family for scoring (Gemini) than for conversation generation (GPT). We report all evaluation dimensions, coefficients, and cross-validation statistics to enable scrutiny of judge behavior. We acknowledge that LLM-assigned scores for subjective dimensions such as strategic adaptation or relational capital may not fully align with human judgments, and we do not claim that high LLM-judge scores necessarily correspond to objectively ``good'' persuasion or negotiation.

\paragraph{Dual-Use Risks.}
This work develops an evaluation procedure for LLM judges of persuasion and negotiation, including archetype-based simulation. While we evaluate these techniques in prosocial (charitable donation) and benign (marketplace negotiation) contexts, we acknowledge that the underlying methodology---archetype-based opponent modeling and automated persuasion scoring---could in principle be repurposed for manipulative applications such as targeted influence operations, deceptive sales tactics, or coercive communication. We emphasize that the primary contribution is an evaluation framework (constructing and validating LLM judges from outcome data) rather than a deployed persuasion system. Understanding how persuasive strategies succeed or fail is a prerequisite for building defenses against manipulative AI, and we believe transparent analysis of these mechanisms serves the research community's ability to identify and mitigate such risks. We do not release trained persuasion agents or persona prompts optimized for real-world deployment.

\paragraph{Synthetic Data.}
All Layer 3 conversations are generated via LLM self-play and are clearly labeled as synthetic throughout the paper. These conversations are not represented as human-produced, and we caution against using synthetic persuasion dialogues as training data without careful consideration of the risks of data contamination and behavioral amplification.

\paragraph{Evaluation of Human Conversations.}
Layers 1 and 2 involve scoring real human conversations from public datasets using automated LLM judges. We note that LLM evaluations of conversational skill may reflect biases related to linguistic style, dialect, or cultural communication norms. Our evaluation is conducted at the aggregate statistical level for framework validation purposes; we do not publish individual-level scores or make claims about the communicative competence of specific crowd workers.

\paragraph{Annotator Recruitment and Human Subjects.}
The $n = 50$ rubric-agreement check (\S\ref{sec:checks}) was rated by three annotators recruited independently of the author group: undergraduate STEM students, approached because their technical background lets them apply a strategic-dialogue rubric competently, but who held no authorship role, financial interest, or other stake in this paper or its findings. This independence was a deliberate design choice: raters drawn from the research team, or with an interest in the outcome, risk unconsciously aligning their scores with whatever would validate the framework, which is precisely the agreement-based failure mode this paper argues against (\S\ref{sec:introduction}). Annotators worked from the same rubric and calibration materials given to the LLM judge (Appendix~\ref{app:prompts}) and were blind to the judge's scores. No compensation was provided. The task asked participants to rate already-public, anonymized dialogue excerpts against a fixed rubric and posed no more than minimal risk to them, and no IRB approval was required.

\newpage
\section*{NeurIPS Paper Checklist}


\begin{enumerate}

\item {\bf Claims}
    \item[] Question: Do the main claims made in the abstract and introduction accurately reflect the paper's contributions and scope?
    \item[] Answer: \answerYes{}
    \item[] Justification: The abstract and introduction claim an outcome-grounded criterion-validity test for LLM judges, phase-dependent predictive structure with sign reversals, and the human-agreement and generic-rubric comparisons; each is supported in Sections 3--5, and the scope of what offline validation can establish is stated in Section 6.

\item {\bf Limitations}
    \item[] Question: Does the paper discuss the limitations of the work performed by the authors?
    \item[] Answer: \answerYes{}
    \item[] Justification: Section 6 discusses manual rubric design and undetected missing dimensions, the transfer of the procedure rather than of a rubric, the human-agreement check being limited to whole conversations, the concurrent rather than prospective nature of offline evidence, and the gap between effectiveness and respect for agency; Section 5.3 discusses the latent-variable bound on continuous outcome prediction.

\item {\bf Theory assumptions and proofs}
    \item[] Question: For each theoretical result, does the paper provide the full set of assumptions and a complete (and correct) proof?
    \item[] Answer: \answerNA{}
    \item[] Justification: The paper contains no theoretical results.

\item {\bf Experimental result reproducibility}
    \item[] Question: Does the paper fully disclose all the information needed to reproduce the main experimental results of the paper to the extent that it affects the main claims and/or conclusions of the paper (regardless of whether the code and data are provided or not)?
    \item[] Answer: \answerYes{}
    \item[] Justification: Both datasets are public; the full judge prompts and rubrics, opponent archetypes, phase segmentation, hyperparameter search, and cross-validation protocol are in the appendices; all models are named commercial APIs used at stated settings ($T = 0.1$, mean of three evaluations for the main GPT-4o mini results; single-sample at low reasoning effort for all GPT-5 results, as stated in Section 3.2).

\item {\bf Open access to data and code}
    \item[] Question: Does the paper provide open access to the data and code, with sufficient instructions to faithfully reproduce the main experimental results, as described in supplemental material?
    \item[] Answer: \answerNo{} 
    \item[] Justification: Both datasets are publicly available and cited; the prompts, rubrics, and regression settings needed to rerun the pipeline are given in the appendices; we do not release code with this submission.

\item {\bf Experimental setting/details}
    \item[] Question: Does the paper specify all the training and test details (e.g., data splits, hyperparameters, how they were chosen, type of optimizer) necessary to understand the results?
    \item[] Answer: \answerYes{}
    \item[] Justification: Section 4 and the appendices specify the phase segmentation, stratified and standard $k$-fold cross-validation, nested cross-validation for headline numbers and folds grouped by branch prefix for Layer 3 (Appendix K), Bayesian hyperparameter selection per quartile and layer, the regressors used, and the judge scoring settings.

\item {\bf Experiment statistical significance}
    \item[] Question: Does the paper report error bars suitably and correctly defined or other appropriate information about the statistical significance of the experiments?
    \item[] Answer: \answerYes{}
    \item[] Justification: Tables report mean $\pm$ standard deviation across the 5 cross-validation folds (not standard error; no division by $\sqrt{n_{\text{folds}}}$ is applied anywhere in the pipeline); the human-agreement comparison additionally uses Fisher-$z$ 95\% confidence intervals (Section 5.4).

\item {\bf Experiments compute resources}
    \item[] Question: For each experiment, does the paper provide sufficient information on the computer resources (type of compute workers, memory, time of execution) needed to reproduce the experiments?
    \item[] Answer: \answerYes{}
    \item[] Justification: All LLM inference uses commercial APIs (GPT-4o mini, GPT-4.1 mini, GPT-5, Gemini) with no local GPU; per-layer API cost is reported in Appendix H. The regressors have at most ten input features and at most 6,682 samples and run on a single CPU.

\item {\bf Code of ethics}
    \item[] Question: Does the research conducted in the paper conform, in every respect, with the NeurIPS Code of Ethics \url{https://neurips.cc/public/EthicsGuidelines}?
    \item[] Answer: \answerYes{}
    \item[] Justification: The work uses public, consented, anonymized datasets, releases no deployable persuasion agents, recruits rubric annotators independently of the author group to avoid stake-driven bias, and discusses dual use and evaluation bias in the Ethics Statement (Appendix N).

\item {\bf Broader impacts}
    \item[] Question: Does the paper discuss both potential positive societal impacts and negative societal impacts of the work performed?
    \item[] Answer: \answerYes{}
    \item[] Justification: Section 6 and Appendix N discuss the positive use of outcome-grounded evaluation for studying and defending against AI influence, the dual-use risk of persuasion scoring, and bias risks in judging human conversations, with mitigations.

\item {\bf Safeguards}
    \item[] Question: Does the paper describe safeguards that have been put in place for responsible release of data or models that have a high risk for misuse (e.g., pre-trained language models, image generators, or scraped datasets)?
    \item[] Answer: \answerYes{}
    \item[] Justification: We release no trained persuasion agents or persona prompts optimized for deployment; the released prompts are evaluation rubrics (Appendix B).

\item {\bf Licenses for existing assets}
    \item[] Question: Are the creators or original owners of assets (e.g., code, data, models), used in the paper, properly credited and are the license and terms of use explicitly mentioned and properly respected?
    \item[] Answer: \answerYes{}
    \item[] Justification: CraigslistBargains and Persuasion for Good are cited and used in accordance with their original research licenses (Appendix N). 

\item {\bf New assets}
    \item[] Question: Are new assets introduced in the paper well documented and is the documentation provided alongside the assets?
    \item[] Answer: \answerYes{}
    \item[] Justification: The negotiation and persuasion rubrics and judge prompts are new assets and are provided in full in Appendix B; no datasets or models are released.

\item {\bf Crowdsourcing and research with human subjects}
    \item[] Question: For crowdsourcing experiments and research with human subjects, does the paper include the full text of instructions given to participants and screenshots, if applicable, as well as details about compensation (if any)?
    \item[] Answer: \answerYes{}
    \item[] Justification: The $n = 50$ rubric-agreement check (Section 5.4) was not crowdsourced; it was rated by three annotators recruited independently of the author group -- undergraduate STEM students with no authorship role, financial interest, or other stake in this paper's outcome, chosen for that independence rather than for convenience -- who worked from the same rubric and calibration materials given to the LLM judge (Appendix B) and were blind to the judge's scores, as described in Appendix~N. No compensation was provided to them to participate.

\item {\bf Institutional review board (IRB) approvals or equivalent for research with human subjects}
    \item[] Question: Does the paper describe potential risks incurred by study participants, whether such risks were disclosed to the subjects, and whether Institutional Review Board (IRB) approvals (or an equivalent approval/review based on the requirements of your country or institution) were obtained?
    \item[] Answer: \answerYes{}
    \item[] Justification: The $n = 50$ rubric-agreement check involved externally recruited annotators rating already-public, anonymized dialogue excerpts against a fixed rubric, a task the paper characterizes as posing no more than minimal risk (Appendix~N). No IRB approval was required.

\item {\bf Declaration of LLM usage}
    \item[] Question: Does the paper describe the usage of LLMs if it is an important, original, or non-standard component of the core methods in this research? Note that if the LLM is used only for writing, editing, or formatting purposes and does \emph{not} impact the core methodology, scientific rigor, or originality of the research, declaration is not required.
    \item[] Answer: \answerYes{}
    \item[] Justification: LLMs are the core method: GPT-4o mini, GPT-5, and Gemini serve as rubric-conditioned judges, and GPT-4o mini agents generate the Layer 3 simulations (Sections 3.2 and 4).

\end{enumerate}

\end{document}